%% file: main.tex
\pdfoutput=1
\documentclass[10pt,twocolumn,letterpaper]{article}
\usepackage[pagenumbers]{cvpr}

\input{preamble}

\input{macros}

\definecolor{cvprblue}{rgb}{0.21,0.49,0.74}
\usepackage[pagebackref,breaklinks,colorlinks,allcolors=cvprblue]{hyperref}
\newcommand{\mref}[1]{\cref{#1}}
\newcommand{\Mref}[1]{\Cref{#1}}

\def\confName{CVPR}
\def\confYear{2027}

\title{Clutch: Reasoning by Consequence with\\Selective Chain-of-Thought for Driving VLAs}
\author{
Jacob Yeung$^{1,2}$ \quad
Wenyuan Zhang$^{1}$ \quad
Nadine Chang$^{1}$ \quad
Michael J.\ Tarr$^{2}$ \\
Deva Ramanan$^{2}$ \quad
Jose M.\ Alvarez$^{1}$ \quad
Pichao Wang$^{1}$ \quad
Ke Chen$^{1}$ \\[0.4em]
$^{1}$NVIDIA \qquad $^{2}$Carnegie Mellon University
}

\begin{document}
\twocolumn[{%
\renewcommand\twocolumn[1][]{#1}%
\maketitle
\vspace{-2.2em}
\begin{center}
  \captionsetup{type=figure}
  \includegraphics[width=\linewidth]{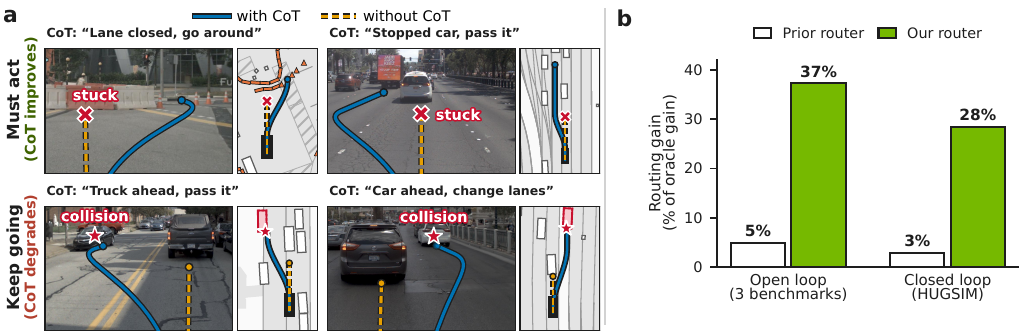}
  \vspace{-1.3em}
  \caption{\textbf{Effect of CoT, and results of selective CoT.} (a)~Trajectories with CoT (blue) and without CoT (orange) when the car must act (top) and when it should keep going (bottom). When the car must act, the trajectory without CoT gets stuck. When the car should keep going, the CoT states an action that is not needed, and the trajectory with CoT collides. (b)~Routing gain of a prior router~\cite{blue} and of our router, as a percentage of the oracle gain, the gain of picking the better trajectory in every scene.}
  \label{fig:teaser}
\end{center}
\vspace{0.6em}
}]
\input{sections/0_abstract}

\input{sections/1_intro}
\input{sections/2_related}
\input{sections/3_setup}

\input{sections/4_when}
\input{sections/final_5_presit}
\input{sections/5c_why}

\input{sections/6_routing}
\input{sections/final_5b_following}

\input{sections/7_experiments}
\input{sections/8_conclusion}
\clearpage
{\small
\bibliographystyle{ieeenat_fullname}
\bibliography{refs}
}
\clearpage
\hypersetup{hypertexnames=false}
\setcounter{page}{1}
\setcounter{section}{0}
\setcounter{table}{0}
\setcounter{figure}{0}
\renewcommand{\thesection}{S\arabic{section}}
\renewcommand{\thetable}{S\arabic{table}}
\renewcommand{\thefigure}{S\arabic{figure}}
\raggedbottom
\maketitlesupplementary
\input{supp/supp_body}

\end{document}

%% file: preamble.tex
\usepackage{microtype}

%% file: macros.tex
\usepackage{multirow}
\usepackage{array}
\usepackage{tabularx}
\usepackage{makecell}
\usepackage{booktabs}
\usepackage{placeins}

\newcommand{\Release}{Alpamayo~1.5\xspace}

\newcommand{\Stwo}{Alpamayo-CF\xspace}
\newcommand{\hugsim}{HUGSIM\xspace}
\newcommand{\navsim}{NAVSIM\xspace}
\newcommand{\nuscenes}{nuScenes\xspace}

\newcommand{\pai}{PhysicalAI-AV\xspace}
\newcommand{\rcell}[1]{\makecell[l]{\csname r#1Cell\endcsname\\[-0.2ex]{\tiny\csname r#1Sub\endcsname}}}
\newcommand{\qcell}[1]{\makecell[l]{\csname q#1Cell\endcsname\\[-0.2ex]{\tiny\csname q#1Sub\endcsname}}}
\newcommand{\rinscell}[1]{\makecell[l]{\csname r#1UCell\endcsname\\[-0.2ex]{\tiny\csname r#1SCell\endcsname}}}

\usepackage{tikz}
\usetikzlibrary{arrows.meta,positioning,fit,shapes.geometric,calc}
\definecolor{C0}{HTML}{1F77B4}
\definecolor{C1}{HTML}{FF7F0E}
\definecolor{C2}{HTML}{2CA02C}
\definecolor{C3}{HTML}{D62728}

\usepackage{colortbl}
\definecolor{cotgood}{HTML}{D3EFE0}
\definecolor{cotbad}{HTML}{F8D0D0}
\newcommand{\cg}[1]{\cellcolor{cotgood}#1}
\newcommand{\cb}[1]{\cellcolor{cotbad}#1}
\definecolor{routercol}{HTML}{EEF7DC}
\definecolor{cruisefill}{HTML}{CFE79A}
\definecolor{nvgreen}{HTML}{76B900}
\definecolor{cfpurple}{HTML}{7B3294}

%% file: sections/0_abstract.tex
\begin{abstract}

Embodied agents must decide when explicit reasoning improves an action, and then carry out the action the reasoning states.
Driving vision-language-action models (VLAs) write their reasoning as a chain of thought (CoT) before they output a trajectory, yet always using CoT yields small gains over never using it and can even degrade driving performance.
Across six VLAs, we find that CoT improves driving performance when the car must act, such as passing a stopped car or taking a turn, and degrades it when the car should keep going in its lane.
CoT degrades driving performance for two reasons: the CoT can be wrong, or the trajectory can fail to `listen' to a right CoT.
We train a router, Clutch, that decides whether to execute the trajectory generated with CoT or the one generated without it, so that the car does not act on a wrong CoT.
The trajectory fails to listen because its decoder learns to rely on the high-dimensional sensor input, which predicts the driver's action in most scenes.
Counterfactual supervision removes this shortcut: we train the decoder on CoTs that state a different action, each paired with a trajectory that carries it out.
Clutch outperforms always and never using CoT for every VLA in every evaluation and achieves over $7\times$ the gain of a prior router.
With counterfactual supervision, CoT improves driving performance over $4\times$ more when the car must act, and Clutch achieves its largest closed-loop gain.
These findings echo a lesson from human cognition: the value of reasoning depends on both its influence on action and the judgment to use it selectively.
\end{abstract}

%% file: sections/1_intro.tex
\section{Introduction}\label{sec:intro}
Embodied agents must continually decide how to act in a changing world.
Robots and autonomous vehicles handle many situations directly from perception, whereas other situations benefit from explicit reasoning about possible actions and their consequences.
Reasoning, however, need not improve every decision: it can introduce unnecessary interventions into behavior that would otherwise succeed.
A general challenge for embodied intelligence is therefore to decide when reasoning improves the action, and then to carry out the action the reasoning states.

This challenge somewhat parallels the distinction in human cognition between fast, automatic (``System~1'') responses and slow, deliberative (``System~2'') reasoning~\cite{kahneman2011thinking,evans2013}.
Just as deliberation in human skill can rescue a poor automatic response or disrupt fluent execution, reasoning is valuable only when the action it produces is better than the action taken without it.

\begin{figure}[t]
\centering
\includegraphics[width=\linewidth]{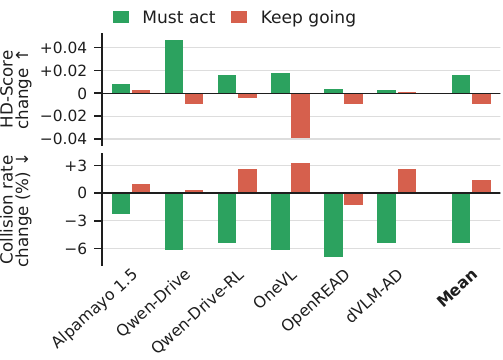}
\vspace{-1.6em}
\caption{\textbf{Effect of CoT when the car must act or should keep going, in closed-loop \hugsim.} Each bar: always using CoT minus never using CoT, in HD-Score (higher is better) and collision rate (\%, lower is better). Must act (green): the car needs to take a different action, e.g., taking a turn or passing a stopped car. Keep going (red): the car continues in its lane.}
\label{fig:act_keep}
\end{figure}

We study reasoning in the context of driving vision-language-action models (VLAs) through the lens of chain of thought (CoT) traces that are generated as intermediates before a final trajectory~\cite{alpamayor1,alpamayo15,emma,autovla,drivevlm,senna,qwendrive,dvlmad,onevl,openread,autodriver2}.
A trajectory generated without CoT resembles a fast System~1 response, and a trajectory generated after CoT resembles slow System~2 deliberation~\cite{drivevlm,adadrive}.
Prior work expects CoT to help most in complex, risky, or rare scenes~\cite{carvla,fasionad,fasionadpp,governorvla}.
In practice, however, CoT yields small or inconsistent gains over direct trajectory generation, and for several VLAs it lowers driving scores and raises collision rates (\cref{fig:act_keep})~\cite{blue,disconnect}.
This raises a central question: when does CoT improve a driving VLA's actions, and when should the VLA act directly?

\begin{figure}[t]
  \centering
  \includegraphics[width=\columnwidth]{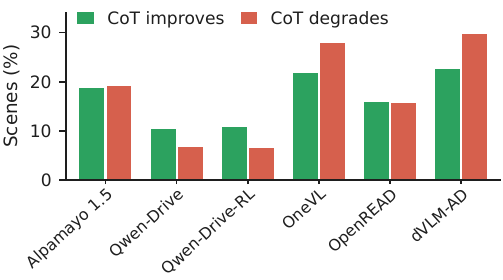}
  \vspace{-0.8em}
  \caption{\textbf{Share of open-loop scenes that CoT improves or degrades.} For each VLA, the share of \navsim, \nuscenes, and \pai scenes in which CoT improves (green) or degrades (red) the score. CoT improves about as many scenes as it degrades. %
  }
  \label{fig:shares}
\end{figure}

We analyze when CoT improves or degrades driving performance for six VLAs, in closed-loop \hugsim~\cite{hugsim} and on three open-loop benchmarks: \navsim~\cite{navsim}, \nuscenes~\cite{nuscenes}, and \pai~\cite{physicalaiav}.
Benchmark averages barely change with CoT because CoT improves about as many scenes as it degrades (\cref{fig:shares}).
Our central finding is that CoT improves driving performance when the car must act and degrades it when the car should keep going (\cref{fig:act_keep}, illustrated in \cref{fig:teaser}a).
When the car must act, for instance to pass a stopped car or take a turn, CoT raises the HD-Score of every VLA.
When the car should keep going in its lane, CoT often states an action that is not needed, such as a pass or a lane change, and the collision rate rises for most VLAs.
Our finding refines the expectation that CoT is most useful in complex or risky scenes~\cite{carvla,fasionad,fasionadpp,governorvla}: across \hugsim difficulty levels, CoT improves driving performance more when the car must act than when it should keep going (\cref{sec:s_complexity}).

CoT degrades driving performance for two reasons: the CoT can be wrong, or the trajectory can fail to `listen' to a right CoT (\cref{sec:why}).
We train a router, Clutch, that decides whether to execute the trajectory generated with CoT or the one generated without it, so that the car does not act on a wrong CoT.
Counterfactual supervision trains the trajectory decoder to carry out the action the CoT states, so that the car acts on a right one.
The two parts need each other: Clutch can only choose between the trajectories the VLA generates, and a trajectory that follows its CoT also follows a wrong one.

Prior driving routers~\cite{adathinkdrive,autovla,blue} decide before the VLA writes its CoT, so they must guess which action the CoT will state and which trajectory will follow from it.
The CoT text alone is not enough either: in half of the open-loop scenes that CoT degrades, the CoT states the same action as the human driver (\cref{fig:correct}).
Clutch instead decides using the trajectories the VLA generates with and without CoT (\cref{fig:method}).
A small MLP uses the VLA's activations, which encode the action the CoT states, and the two trajectories as input, and selects the trajectory to execute.
Clutch achieves over $7\times$ the gain of a prior router~\cite{blue} (\cref{fig:teaser}b, \cref{tab:blue_ladder}) and outperforms always and never using CoT for every VLA in every open-loop and closed-loop evaluation (\cref{tab:hugsim}).

In language models, the final answer does not always follow from the chain of thought the model writes~\cite{turpin2023,lanham2023}.
We find the same in driving VLAs: when we give \Release a CoT that states a different action than the human driver took, its trajectory ignores the CoT over four times out of five (\cref{tab:cf_payoff}).
We attribute this to how VLAs learn.
Most of the time, the car should keep going~\cite{li2024egostatus}, so the sensor input alone predicts the driver's trajectory, and the decoder learns to rely on the input when it disagrees with the CoT.
Counterfactual supervision trains the decoder on scenes paired with a CoT that states a different action and a trajectory that carries it out (\cref{fig:method}c).
CoT then improves driving performance over $4\times$ more when the car must act (\cref{tab:cf_payoff}).
Without counterfactual supervision, Clutch outperforms always and never using CoT for \Release only when the car should keep going.
With it, Clutch outperforms both when the car must act too, and it achieves its largest closed-loop gain (\cref{tab:hugsim_router_bytype,tab:hugsim}).

We make three main contributions:
\begin{enumerate}
\item We show that CoT improves the driving performance of VLAs when the car must act and degrades it when the car should keep going. CoT degrades driving performance for two reasons: the CoT can be wrong, or the trajectory can fail to listen to a right CoT.
\item We propose Clutch, a router that selects the trajectory with or without CoT after the VLA generates both. Clutch outperforms always and never using CoT for every VLA in every evaluation and achieves over $7\times$ the gain of a prior router.
\item We propose counterfactual supervision over the CoT, which trains the trajectory decoder on CoTs that state a different action, each paired with a trajectory that carries it out. With it, CoT improves driving performance over $4\times$ more when the car must act, and Clutch achieves its largest closed-loop gain.
\end{enumerate}

%% file: sections/2_related.tex
\begin{figure}[t]
\centering
\includegraphics[width=\columnwidth]{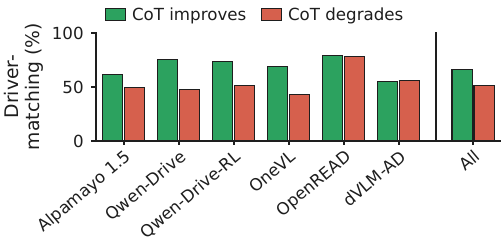}
\vspace{-0.8em}
\caption{\textbf{Driver-matching CoTs in the scenes that CoT improves and degrades.} For each VLA, the share of open-loop scenes whose CoT states the human driver's action, among the scenes that CoT improves (green) and those that CoT degrades (red). All: the six VLAs together. CoT matches the driver more often in the scenes it improves. Still, half of the scenes it degrades have a driver-matching CoT.}
\label{fig:correct}
\end{figure}

\section{Related work}\label{sec:related}

\paragraph{Reasoning in driving VLAs.}
Alpamayo~\cite{alpamayor1,alpamayo15}, Qwen-Drive~\cite{qwendrive}, ReCogDrive~\cite{recogdrive}, ORION~\cite{orion}, and Senna~\cite{senna} pair a VLM with a separate trajectory decoder or planner, whereas EMMA~\cite{emma}, DriveVLM~\cite{drivevlm}, AutoVLA~\cite{autovla}, OpenREAD~\cite{openread}, OneVL~\cite{onevl}, and AutoDrive-R2~\cite{autodriver2} output trajectories as text or action tokens, and dVLM-AD~\cite{dvlmad} denoises its CoT and trajectory tokens jointly.
Prior studies compare always and never using CoT through benchmark averages~\cite{disconnect}, which hide whether CoT improves or degrades each scene.
We compare the two trajectories of each VLA in every scene.
Their score difference shows when CoT improves driving performance, and it supervises Clutch.

\paragraph{Routers and adaptive reasoning.}
Selective classification and learning to defer choose among predictors under uncertainty~\cite{geifman2017,madras2018}, while adaptive reasoning methods decide when extra tokens justify their compute cost~\cite{sprague,thinkonlywhenneed,reasoningresource}.
In autonomous driving, AdaThinkDrive~\cite{adathinkdrive}, AutoVLA~\cite{autovla}, Counterfactual VLA~\cite{cfvla}, and fast-and-slow planners~\cite{adadrive,dualprocess,deead,driveagentr1,fasionad,fasionadpp,asscg} finetune the planner to reason in complex scenes, CAR-VLA~\cite{carvla} adapts reasoning to scene complexity and risk, and GovernorVLA~\cite{governorvla} adapts it to long-tail scenes.
STEER~\cite{steer} and IRR-Drive~\cite{irrdrive} train the VLA with reinforcement learning to decide when to reason.
BLUE~\cite{blue} trains a router on the activations of a frozen VLA before it writes its CoT.
Rather than gating reasoning by scene complexity before it runs, Clutch routes by consequence: it uses the candidate trajectories and outcome-weighted supervision to select CoT only when it improves the action.

\paragraph{Actions that follow language.}
Language and vision-language models often write a chain of thought that their outputs do not follow~\cite{turpin2023,lanham2023,disconnect,vlafaithful}.
Vision-and-language navigation agents can also ignore language: agents given no instruction outperform published baselines~\cite{thomason2019}, and training on new paths paired with instructions that describe them improves instruction following~\cite{fried2018,fu2020aps}.
CAST~\cite{cast} adds counterfactual pairs of instructions and actions to robot navigation data, and its policy then follows instructions more often.
In driving, SimLingo~\cite{simlingo} trains its actions to follow language instructions, and Alpamayo-R1~\cite{alpamayor1} rewards consistency between reasoning and action.
Our counterfactual supervision applies the insight of CAST to CoT, which the VLA generates itself: we pair a CoT that states a different action with a recorded trajectory that carries it out.

\paragraph{Open- and closed-loop evaluation.}
Open-loop benchmarks such as \nuscenes~\cite{nuscenes} and \pai~\cite{physicalaiav} measure displacement error from the human driver's trajectory, while \navsim~\cite{navsim} scores the trajectory for collisions, drivable-area compliance, and progress in a non-reactive simulation.
Closed-loop simulators such as \hugsim~\cite{hugsim} and CARLA~\cite{carla} let errors compound over many steps, which open-loop benchmarks miss.
We evaluate in closed-loop \hugsim and on three open-loop benchmarks.

%% file: sections/3_setup.tex
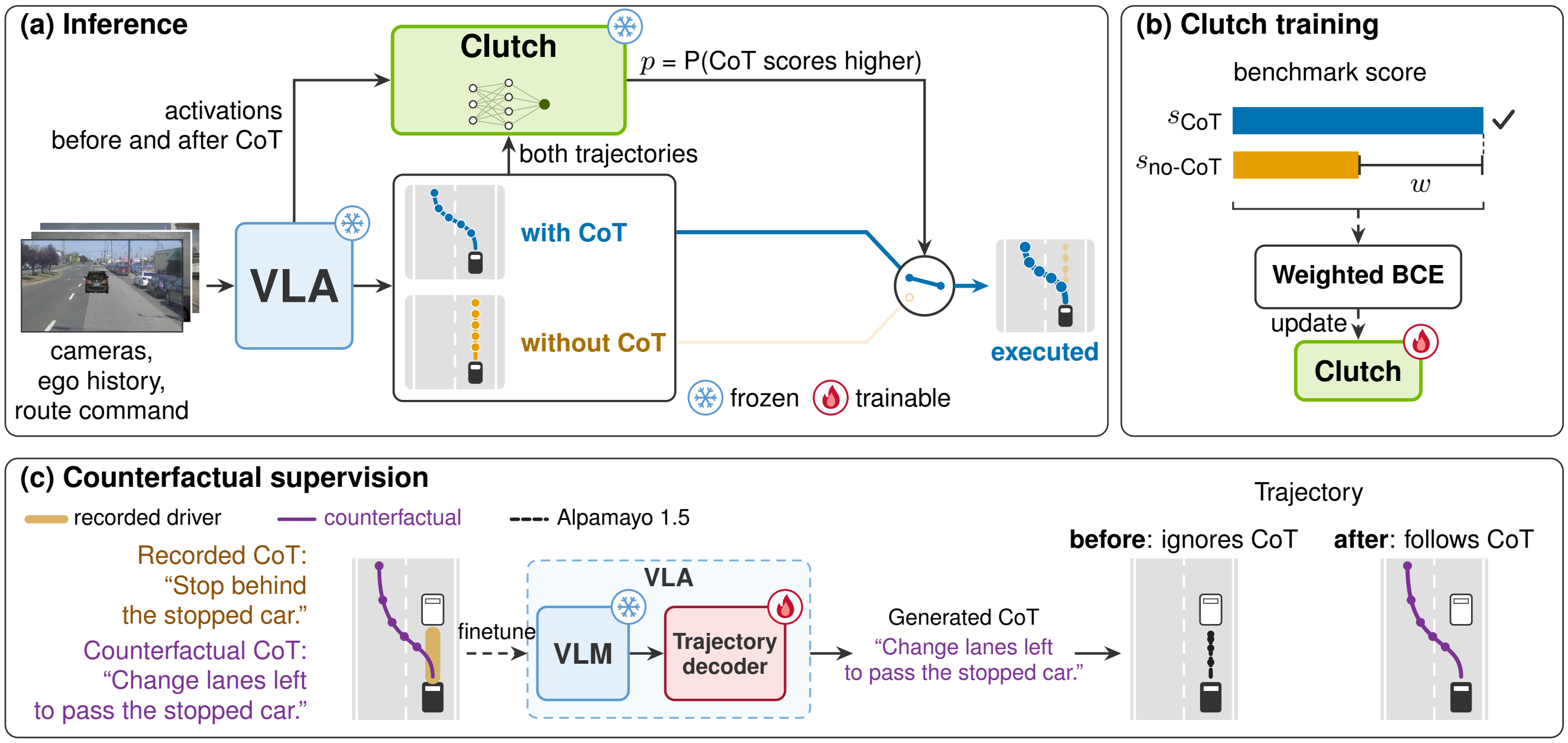
\begin{figure*}[t]
  \centering
  \resizebox{\linewidth}{!}{\input{figures/fig_method_final}}
  \vspace{-0.5em}
  \caption{\textbf{Method overview.} (a)~The frozen VLA generates a trajectory with CoT and one without, and Clutch uses both trajectories and the VLA's activations as input to select which one to execute. (b)~We train Clutch with a binary cross-entropy weighted by the score gap $w$. (c)~Counterfactual supervision finetunes the VLA's trajectory decoder (with the VLM frozen) on CoTs that state a different action than the human driver took, each paired with a recorded trajectory that carries it out. Before counterfactual supervision (\Release), the trajectory can ignore the CoT, and after it (our Alpamayo-CF), the trajectory follows the CoT. Clutch in (a) then selects between the trajectories of Alpamayo-CF.}
  \label{fig:method}
\end{figure*}

\section{Chain of thought in driving VLAs: an analysis}\label{sec:analysis}

We test when CoT improves the driving performance of six released VLAs.
In every scene, we generate one trajectory with CoT and one without CoT from each VLA and compare their scores.
We find three things.
First, benchmark averages hide large per-scene effects (\cref{sec:levels}).
Second, CoT improves driving performance when the car must act and degrades it when the car should keep going (\cref{sec:when}).
Third, CoT degrades driving performance for two reasons: the CoT can be wrong, or the trajectory can fail to listen to a right CoT (\cref{sec:why}).

\subsection{Setup}\label{sec:setup}

\paragraph{Evaluated VLAs.}
We evaluate six released driving VLAs: Alpamayo~1.5~\cite{alpamayo15}, Qwen-Drive and Qwen-Drive-RL~\cite{qwendrive}, OneVL~\cite{onevl}, OpenREAD~\cite{openread}, and dVLM-AD~\cite{dvlmad}. %
We generate a trajectory with CoT and a trajectory without CoT from each VLA, using its default decoding settings (\cref{sec:s_models}). %

\paragraph{Benchmarks.}
We evaluate in closed-loop \hugsim~\cite{hugsim} and score each drive with the benchmark's HD-Score, which combines safety, comfort, and route completion (higher is better).
We also evaluate on three open-loop benchmarks: \navsim navtest~\cite{navsim} (PDMS, higher is better), \nuscenes val~\cite{nuscenes} (L2 error, lower is better), and the official \pai test set~\cite{physicalaiav} (ADE, lower is better).
We include the comprehensive evaluation details of all four benchmarks in \cref{sec:s_models}. %
We call a scene \emph{improved} or \emph{degraded} when CoT changes its score by more than a small margin, and \emph{unchanged} otherwise (\cref{sec:s_models}). %

%% file: figures/fig_method_final.tex
\begin{tikzpicture}[x=1cm, y=1cm, font=\sffamily\footnotesize,
  >={Stealth[length=1.9mm, width=1.6mm]},
  ar/.style={->, line width=0.8pt, ink},
  tr/.style={->, line width=0.8pt, ink, dash pattern=on 3pt off 2pt},
  panel/.style={draw=ink, line width=0.5pt, rounded corners=4pt, fill=white},
  box/.style={draw=ink, line width=0.7pt, rounded corners=3pt, fill=white},
  vlabox/.style={draw=vlaBlue, line width=0.8pt, rounded corners=3pt, fill=vlaFill},
  rtbox/.style={draw=nvGreen, line width=1.1pt, rounded corners=3pt, fill=rtFill},
  lb/.style={inner sep=0pt, text=black},
  wp/.style={circle, inner sep=0pt, minimum size=#1},
]
\definecolor{ink}{HTML}{333333}
\definecolor{cotBlue}{HTML}{0072B2}
\definecolor{noOrange}{HTML}{E69F00}\definecolor{noOrangeText}{HTML}{A86F00}
\definecolor{cfPurple}{HTML}{7B3294}
\definecolor{driverBand}{HTML}{D8B365}\definecolor{driverText}{HTML}{8C510A}\definecolor{baseBlack}{HTML}{1E1E1E}
\definecolor{vlaFill}{HTML}{E3F0FA}\definecolor{vlaBlue}{HTML}{5B9BD5}
\definecolor{nvGreen}{HTML}{76B900}\definecolor{rtFill}{HTML}{E5F3CC}\definecolor{nvDark}{HTML}{3F6300}
\definecolor{fireRed}{HTML}{C8102E}\definecolor{fireLight}{HTML}{F28C8C}
\colorlet{roadGray}{black!12}
\def\sub#1{\text{\fontsize{7}{7}\selectfont #1}}
\def\M#1{{\small$#1$}}
\def\snowicon#1{\begin{scope}[shift={#1}]
  \fill[white] (0,0) circle (0.19); \draw[vlaBlue, line width=0.6pt] (0,0) circle (0.19);
  \foreach \a in {0,60,120} {\draw[vlaBlue, line width=0.6pt, rotate=\a] (-0.125,0) -- (0.125,0);}
  \foreach \a in {0,60,...,300} {\draw[vlaBlue, line width=0.45pt, rotate=\a] (0.075,0) -- (0.11,0.035) (0.075,0) -- (0.11,-0.035);}
  \end{scope}}
\def\flameicon#1{\begin{scope}[shift={#1}]
  \fill[white] (0,0) circle (0.19); \draw[fireRed, line width=0.6pt] (0,0) circle (0.19);
  \fill[fireRed] (0,-0.125) .. controls (-0.10,-0.125) and (-0.115,-0.02) .. (-0.065,0.045)
     .. controls (-0.055,0.005) and (-0.035,-0.005) .. (-0.025,0.015)
     .. controls (-0.035,0.08) and (0.0,0.125) .. (0.025,0.145)
     .. controls (0.03,0.085) and (0.105,0.05) .. (0.10,-0.035)
     .. controls (0.095,-0.095) and (0.055,-0.125) .. (0,-0.125) -- cycle;
  \fill[fireLight] (0.005,-0.10) .. controls (-0.05,-0.10) and (-0.055,-0.04) .. (-0.03,-0.01)
     .. controls (-0.02,0.02) and (0.0,0.04) .. (0.01,0.06)
     .. controls (0.02,0.02) and (0.055,0.0) .. (0.05,-0.05)
     .. controls (0.045,-0.085) and (0.03,-0.10) .. (0.005,-0.10) -- cycle;
  \end{scope}}
\def\chk#1{\draw[ink, line width=1.2pt, line cap=round, line join=round, shift={#1}] (-0.10,0.0) -- (-0.03,-0.08) -- (0.11,0.10);}
\def\crossmark#1{\draw[ink, line width=1.2pt, line cap=round, shift={#1}] (-0.08,-0.08) -- (0.08,0.08) (-0.08,0.08) -- (0.08,-0.08);}
\def\road{%
  \fill[roadGray, rounded corners=2pt] (0,0) rectangle (1.8,1.7);
  \draw[white, line width=0.8pt] (0.16,0) -- (0.16,1.7) (1.64,0) -- (1.64,1.7);
  \draw[white, line width=0.8pt, dash pattern=on 4pt off 3pt] (0.90,0) -- (0.90,1.7);
  \fill[ink, rounded corners=1.2pt] (1.14,0.10) rectangle (1.40,0.50);
  \fill[white, rounded corners=0.6pt] (1.18,0.36) rectangle (1.36,0.44);}
\def\trajC#1#2#3{%
  \draw[cotBlue, line width=#1, line cap=round, opacity=#3] (1.27,0.56) .. controls (1.27,1.15) and (0.53,0.95) .. (0.53,1.56);
  \foreach \t in {0.2,0.4,0.6,0.8,1.0} {\path (1.27,0.56) .. controls (1.27,1.15) and (0.53,0.95) .. (0.53,1.56) node[wp=#2, fill=cotBlue, draw=white, line width=0.3pt, opacity=#3, pos=\t] {};}}
\def\trajN#1#2#3{%
  \draw[noOrange, line width=#1, line cap=round, dash pattern=on 2.5pt off 1.7pt, opacity=#3] (1.27,0.56) -- (1.27,1.56);
  \foreach \t in {0.2,0.4,0.6,0.8,1.0} {\path (1.27,0.56) -- (1.27,1.56) node[wp=#2, fill=noOrange, draw=white, line width=0.3pt, opacity=#3, pos=\t] {};}}
\def\xroad{%
  \fill[white] (0,0) rectangle (1.8,1.8);
  \fill[roadGray] (0.50,0) rectangle (1.30,1.8);
  \fill[roadGray] (1.30,0.92) rectangle (1.8,1.58);
  \draw[white, line width=0.7pt, dash pattern=on 3pt off 2.5pt] (0.90,0) -- (0.90,0.88) (0.90,1.62) -- (0.90,1.8) (1.34,1.25) -- (1.8,1.25);
  \draw[ink, line width=0.4pt] (0,0) rectangle (1.8,1.8);
  \fill[ink, rounded corners=1.2pt] (0.99,0.10) rectangle (1.21,0.44);
  \fill[white, rounded corners=0.6pt] (1.03,0.33) rectangle (1.17,0.39);}
\def\pStraight{(1.10,0.50) -- (1.10,1.68)}
\def\pRight{(1.10,0.50) .. controls (1.10,1.12) and (1.18,1.09) .. (1.72,1.09)}
\def\xtraj#1#2#3#4{%
  \draw[#2, line width=#3, line cap=round, #4] #1;
  \foreach \t in {0.2,0.4,0.6,0.8,1.0} {\path #1 node[wp=1.3mm, fill=#2, draw=white, line width=0.3pt, pos=\t] {};}}
\def\bubble#1#2#3#4{\begin{scope}[shift={#1}]
  \draw[#3, line width=0.7pt, fill=white, rounded corners=4pt] (0,0) rectangle (#2,0.52);
  \fill[white] (#2-0.02,0.16) -- (#2+0.17,0.26) -- (#2-0.02,0.36) -- cycle;
  \draw[#3, line width=0.7pt] (#2,0.16) -- (#2+0.17,0.26) -- (#2,0.36);
  \node[lb, text=#3, anchor=center] at (0.5*#2,0.26) {#4};
  \end{scope}}
\useasboundingbox (0,-0.17) rectangle (17.4625,8.07);
\begin{scope}[yshift=-0.38cm]

\draw[panel] (0.02,3.62) rectangle (12.35,8.43);
\node[lb, anchor=base west, font=\sffamily\small\bfseries] at (0.18,8.12) {(a) Inference};
\def\yM{5.30}\def\yC{5.90}\def\yN{4.67}\def\xS{10.30}
\begin{scope}[shift={(0.20,0.20)}]
  \clip (0.20,4.785) rectangle (2.00,5.815);
  \node[anchor=center, inner sep=0pt] at (1.10,5.30) {\includegraphics[height=1.03cm]{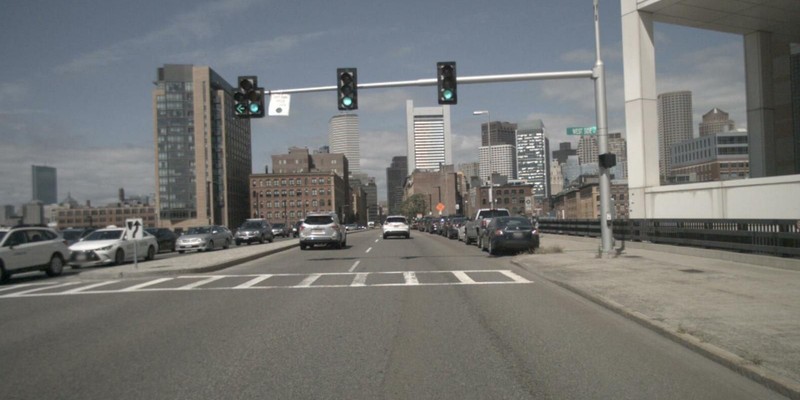}};
\end{scope}
\draw[white, line width=0.6pt] (0.40,4.985) rectangle (2.20,6.015);
\begin{scope}[shift={(0.10,0.10)}]
  \clip (0.20,4.785) rectangle (2.00,5.815);
  \node[anchor=center, inner sep=0pt] at (1.10,5.30) {\includegraphics[height=1.03cm]{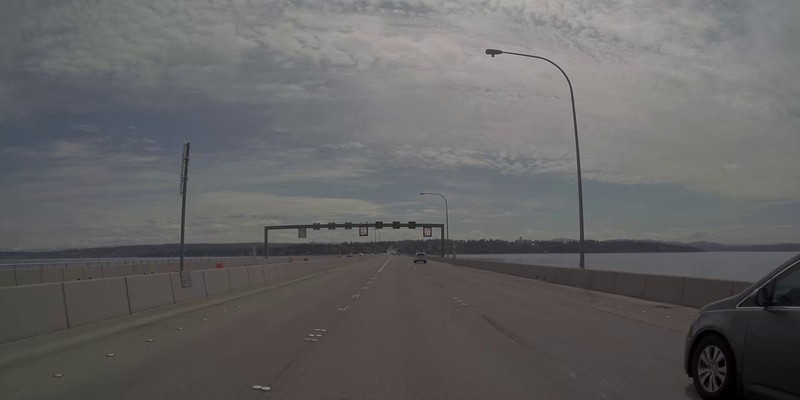}};
\end{scope}
\draw[white, line width=0.6pt] (0.30,4.885) rectangle (2.10,5.915);
\node[anchor=south west, inner sep=0pt] at (0.20,4.785) {\includegraphics[width=1.80cm, height=1.03cm]{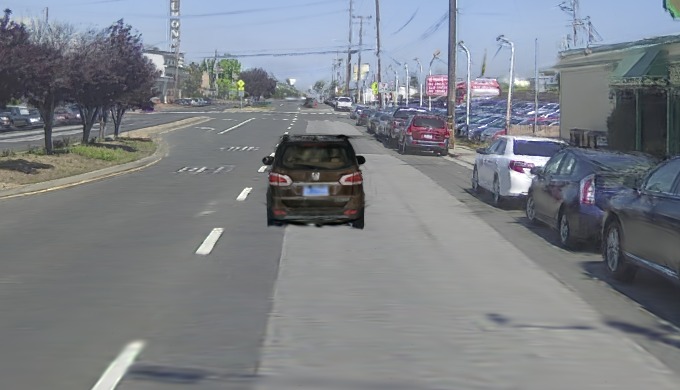}};
\draw[ink, line width=0.4pt] (0.20,4.785) rectangle (2.00,5.815);
\node[anchor=north, align=center, inner sep=0pt] at (1.10,4.64) {cameras,\\ego history,\\route command};
\node[vlabox, minimum width=1.30cm, minimum height=1.40cm] (vla) at (3.25,\yM) {};
\node[lb, font=\sffamily\Large\bfseries, text=ink] at (3.25,\yM) {VLA};
\snowicon{(3.90,\yM+0.70)}
\draw[ar] (2.27,\yM) -- (vla.west);
\node[box, minimum width=3.15cm, minimum height=2.53cm, anchor=south west] (tb) at (4.35,4.00) {};
\begin{scope}[shift={(4.49,\yC-0.527)}, scale=0.62]\road\trajC{1.2pt}{1.0mm}{1}\end{scope}
\begin{scope}[shift={(4.49,\yN-0.527)}, scale=0.62]\road\trajN{1.2pt}{1.0mm}{1}\end{scope}
\node[lb, anchor=west, font=\sffamily\footnotesize\bfseries, text=cotBlue] at (5.78,\yC) {with CoT};
\node[lb, anchor=west, font=\sffamily\footnotesize\bfseries, text=noOrangeText] at (5.78,\yN) {without CoT};
\draw[ar] (vla.east) -- (tb.west |- 0,\yM);
\node[rtbox, minimum width=2.60cm, minimum height=1.20cm] (rt) at (5.65,7.60) {};
\node[lb, anchor=base, font=\sffamily\normalsize\bfseries] at (5.65,7.86) {Clutch};
\begin{scope}[shift={(5.25,7.33)}]
  \foreach \a in {-0.18,0,0.18} {\foreach \b in {-0.24,-0.08,0.08,0.24} {\draw[nvDark!45, line width=0.3pt] (0,\a) -- (0.40,\b);}}
  \foreach \b in {-0.24,-0.08,0.08,0.24} {\draw[nvDark!45, line width=0.3pt] (0.40,\b) -- (0.80,0);}
  \foreach \a in {-0.18,0,0.18} {\fill[white, draw=ink, line width=0.4pt] (0,\a) circle (0.040);}
  \foreach \b in {-0.24,-0.08,0.08,0.24} {\fill[white, draw=ink, line width=0.4pt] (0.40,\b) circle (0.040);}
  \fill[nvDark] (0.80,0) circle (0.060);
\end{scope}
\snowicon{(6.95,8.20)}
\draw[ar] (5.65,6.53) -- (rt.south) node[midway, right=3pt, lb] {both trajectories};
\draw[ar] (vla.north) -- (3.25,7.60) -- (rt.west);
\node[lb, anchor=east, align=right] at (3.13,7.10) {activations\\before and after CoT};
\draw[ar] (rt.east) -- (\xS,7.60) -- (\xS,\yM+0.33);
\node[lb, anchor=base] at (8.70,7.72) {\M{p} = P(CoT scores higher)};
\draw[cotBlue, line width=1.3pt] (tb.east |- 0,\yC) -- (\xS-0.65,\yC) -- (\xS-0.17,\yM+0.09);
\draw[noOrange, line width=1.0pt, opacity=0.18] (tb.east |- 0,\yN) -- (\xS-0.65,\yN) -- (\xS-0.17,\yM-0.13);
\fill[white] (\xS,\yM) circle (0.33);
\draw[cotBlue, line width=1.3pt] (\xS-0.17,\yM+0.09) -- (\xS+0.18,\yM);
\fill[cotBlue] (\xS-0.17,\yM+0.09) circle (0.045);
\fill[white, draw=noOrange, draw opacity=0.35, line width=0.6pt] (\xS-0.17,\yM-0.13) circle (0.04);
\fill[cotBlue] (\xS+0.18,\yM) circle (0.045);
\draw[ink, line width=0.8pt] (\xS,\yM) circle (0.33);
\draw[->, cotBlue, line width=1.3pt] (\xS+0.33,\yM) -- (11.02,\yM);
\begin{scope}[shift={(11.10,\yM-0.519)}, scale=0.611]\road\trajN{1.0pt}{1.0mm}{0.20}\trajC{1.8pt}{1.3mm}{1}\end{scope}
\node[lb, anchor=base, text=cotBlue, font=\sffamily\footnotesize\bfseries] at (11.65,4.47) {executed};
\snowicon{(7.85,4.05)} \node[lb, anchor=west] at (8.12,4.05) {frozen};
\flameicon{(9.25,4.05)} \node[lb, anchor=west] at (9.52,4.05) {trainable};

\draw[panel] (12.50,3.62) rectangle (17.44,8.43);
\node[lb, anchor=base west, font=\sffamily\small\bfseries] at (12.66,8.12) {(b) Clutch training};
\def\xz{13.75}
\node[lb, anchor=base west] at (\xz,7.60) {benchmark score};
\fill[cotBlue] (\xz,7.00) rectangle (\xz+2.80,7.30);
\fill[noOrange] (\xz,6.50) rectangle (\xz+1.40,6.80);
\node[lb, anchor=east] at (\xz-0.10,7.15) {\M{s_{\sub{CoT}}}};
\node[lb, anchor=east] at (\xz-0.10,6.65) {\M{s_{\sub{no-CoT}}}};
\chk{(\xz+3.02,7.15)}
\draw[ink, line width=0.5pt, dash pattern=on 1.5pt off 1pt] (\xz+2.80,7.00) -- (\xz+2.80,6.77);
\draw[ink, line width=0.8pt, {Bar[width=2.2mm]}-{Bar[width=2.2mm]}] (\xz+1.40,6.65) -- (\xz+2.80,6.65);
\node[lb, anchor=north, inner sep=1pt] at (\xz+2.10,6.53) {\M{w}};
\draw[ink, line width=0.6pt] (\xz,6.24) -- (\xz,6.16) -- (\xz+2.80,6.16) -- (\xz+2.80,6.24);
\node[box, minimum width=2.30cm, minimum height=0.70cm, font=\sffamily\footnotesize\bfseries] (bce) at (\xz+1.40,5.40) {Weighted BCE};
\draw[tr] (\xz+1.40,6.16) -- (bce.north);
\node[rtbox, minimum width=1.40cm, minimum height=0.65cm, font=\sffamily\small\bfseries] (rtb) at (\xz+1.40,4.35) {Clutch};
\flameicon{(\xz+2.10,4.675)}
\draw[tr] (bce.south) -- (rtb.north) node[midway, left=3pt, lb] {update};
\end{scope}

\begin{scope}[yshift=-0.43cm]
\draw[panel] (0.02,0.30) rectangle (17.44,3.42);
\node[lb, anchor=base west, font=\sffamily\small\bfseries] at (0.18,3.10) {(c) Counterfactual supervision};
\colorlet{carInk}{ink}
\def\passroad{%
  \fill[roadGray] (0,0) rectangle (1.2,1.8);
  \draw[white, line width=0.8pt] (0.05,0) -- (0.05,1.8) (1.15,0) -- (1.15,1.8);
  \draw[white, line width=0.8pt, dash pattern=on 4pt off 3pt] (0.60,0) -- (0.60,1.8);
  \fill[carInk, rounded corners=1pt] (0.78,0.08) rectangle (1.02,0.42);
  \fill[white] (0.82,0.32) rectangle (0.98,0.37);
  \filldraw[fill=white, draw=carInk, line width=0.5pt, rounded corners=1pt] (0.78,1.06) rectangle (1.02,1.40);
  \draw[carInk, line width=0.3pt] (0.82,1.30) rectangle (0.98,1.35);}
\def\stopwp#1#2{%
  \draw[#1, line width=#2, line cap=round] (0.90,0.48) -- (0.90,0.97);
  \foreach \yy in {0.64,0.80,0.90,0.955} {\fill[#1] (0.90,\yy) circle (0.040);}}
\def\pPass{(0.90,0.48) .. controls (0.90,0.95) and (0.30,0.75) .. (0.30,1.72)}
\def\passwp#1#2{%
  \draw[#1, line width=#2, line cap=round] \pPass;
  \foreach \t in {0.36,0.52,0.68,0.84,1.0} {\path \pPass node[wp=1.0mm, fill=#1, pos=\t] {};}}
\node[lb, anchor=east, align=right, text=driverText] at (3.40,1.98) {Recorded CoT:\\``Stop behind\\the stopped car.''};
\node[lb, anchor=east, align=right, text=cfPurple] at (3.40,0.92) {Counterfactual CoT:\\``Change lanes left\\to pass the stopped car.''};
\draw[driverBand, line width=2.6pt, line cap=round] (0.28,2.74) -- (0.68,2.74);
\node[lb, anchor=base west, font=\sffamily\scriptsize] at (0.78,2.68) {recorded driver};
\draw[cfPurple, line width=1.1pt, line cap=round] (3.08,2.74) -- (3.48,2.74);
\node[lb, anchor=base west, font=\sffamily\scriptsize, text=cfPurple] at (3.58,2.68) {counterfactual};
\draw[baseBlack, line width=1.1pt, line cap=round, dash pattern=on 2.2pt off 1.4pt] (5.68,2.74) -- (6.08,2.74);
\node[lb, anchor=base west, font=\sffamily\scriptsize] at (6.18,2.68) {Alpamayo 1.5};
\begin{scope}[shift={(3.90,0.50)}]\passroad
  \draw[driverBand, line width=4.8pt, line cap=round] (0.90,0.48) -- (0.90,0.955);  %
  \passwp{cfPurple}{1.2pt}
\end{scope}
\draw[draw=vlaBlue!80, line width=0.6pt, dash pattern=on 3pt off 2pt, rounded corners=3pt, fill=vlaFill!35] (5.86,0.52) rectangle (9.02,2.28);
\node[lb, anchor=north, font=\sffamily\footnotesize\bfseries, text=ink] at (7.44,2.20) {VLA};
\node[vlabox, minimum width=1.02cm, minimum height=1.04cm] (vlm) at (6.48,1.24) {};
\node[lb, font=\sffamily\small\bfseries, text=ink] at (6.48,1.24) {VLM};
\snowicon{(6.99,1.76)}
\node[draw=fireRed!75!ink, line width=0.8pt, rounded corners=3pt, fill=fireLight!24, minimum width=1.34cm, minimum height=1.04cm] (dec) at (8.07,1.24) {};
\node[lb, align=center, font=\sffamily\scriptsize\bfseries, text=ink] at (8.07,1.24) {Trajectory\\decoder};
\flameicon{(8.74,1.76)}
\draw[ar] (vlm.east) -- (dec.west);
\draw[tr] (5.18,1.24) -- (5.86,1.24);
\node[lb, anchor=base, font=\sffamily\scriptsize] at (5.52,1.40) {finetune};
\draw[ar] (9.02,1.24) -- (9.50,1.24);
\node[lb, anchor=center, align=center, font=\sffamily\scriptsize] at (10.74,1.32) {Generated CoT\\[1.5pt]\textcolor{cfPurple}{``Change lanes left}\\\textcolor{cfPurple}{to pass the stopped car.''}};
\draw[ar] (11.98,1.24) -- (12.50,1.24);
\node[lb, anchor=base, font=\sffamily\footnotesize] at (14.60,2.95) {Trajectory};
\begin{scope}[shift={(12.60,0.50)}]\passroad\stopwp{baseBlack, dash pattern=on 2.2pt off 1.4pt}{1.3pt}\end{scope}  %
\node[lb, anchor=base] at (13.20,2.42) {\textbf{before}: ignores CoT};
\begin{scope}[shift={(15.40,0.50)}]\passroad\passwp{cfPurple}{1.3pt}\end{scope}  %
\node[lb, anchor=base] at (16.00,2.42) {\textbf{after}: follows CoT};
\end{scope}
\end{tikzpicture}%

%% file: sections/4_when.tex
\subsection{Benchmark averages hide opposing per-scene effects}\label{sec:levels}

As we see in \cref{tab:hugsim}, for each benchmark the \textbf{Never CoT} and \textbf{Always CoT} columns are close for most VLAs, making it seem like CoT barely changes the performance.
Per scene, however, CoT changes the score in up to half of the open-loop scenes, and it improves about as many scenes as it degrades (\cref{fig:shares}).
The gains in the scenes CoT improves therefore cancel the losses in the scenes it degrades.
A router that chooses per scene could keep the gains and avoid the losses.

%% file: sections/final_5_presit.tex
\begin{table*}[t]
  \centering
  \scriptsize
  \setlength{\tabcolsep}{2.2pt}
  \caption{\textbf{Closed-loop and open-loop results.} Never and Always: the VLA with CoT always off or always on (in \hugsim, throughout each drive). BLUE~\cite{blue}: a prior router that decides before the VLA writes its CoT. Alpamayo-CF (ours): Alpamayo 1.5 finetuned with our counterfactual supervision and GRPO. Alpamayo-SFT, our control, is finetuned on the same data without counterfactual examples or GRPO. Bold: best in each row and benchmark.}
  \label{tab:hugsim}\label{tab:levels}\label{tab:main_results}
  \input{tables/tab_main_results}
  \vspace{-0.6em}
\end{table*}

\subsection{CoT improves driving performance when the car must act and degrades it when the car should keep going}\label{sec:when}

Prior work expects CoT to help most in complex or risky scenes~\cite{carvla,fasionad,governorvla}.
We hypothesize instead that CoT improves driving performance when the car must act and degrades it when the car should keep going.
When the car must act, the CoT can state the action the scene requires.
When the car should keep going, an action the CoT states that is not needed can disrupt driving that would otherwise succeed.
To test this, we group the closed-loop \hugsim scenarios by what the car must do.
In \emph{keep-going} scenarios, the car continues in its lane.
In \emph{must-act} scenarios, the car needs to take a different action, e.g., taking a turn or passing a stopped car.

\textbf{We find that when the car must act, CoT raises the HD-Score and lowers the collision rate of every VLA} (\cref{fig:act_keep}).
When the car should keep going, CoT often states an action that is not needed, such as a pass or a lane change, and the collision rate rises for most VLAs (\cref{fig:act_keep}, \cref{sec:s_closed_main}).
Across \hugsim difficulty levels, CoT improves driving performance more when the car must act than when it should keep going, so what the car must do matters more than how complex the scene is (\cref{sec:s_complexity}).

%% file: tables/tab_main_results.tex
\begingroup
\setlength{\fboxsep}{1pt}\setlength{\fboxrule}{0.6pt}
\newcommand{\fullcell}[1]{\fcolorbox{nvgreen}{cruisefill}{\textbf{#1}}}
\begin{tabular*}{\textwidth}{@{\extracolsep{\fill}}l rrr>{\columncolor{routercol}}r @{\hspace{6pt}} rrr>{\columncolor{routercol}}r @{\hspace{6pt}} rrr>{\columncolor{routercol}}r @{\hspace{6pt}} rrr>{\columncolor{routercol}}r@{}}
\toprule
 & \multicolumn{4}{c}{Closed loop} & \multicolumn{12}{c}{Open loop} \\
\cmidrule(lr){2-5}\cmidrule(l){6-17}
 & \multicolumn{4}{c}{\hugsim (HD-Score $\uparrow$)} & \multicolumn{4}{c}{\navsim (PDMS $\uparrow$)} & \multicolumn{4}{c}{\nuscenes (L2, m $\downarrow$)} & \multicolumn{4}{c}{\pai (ADE, m $\downarrow$)} \\
\cmidrule(lr){2-5}\cmidrule(lr){6-9}\cmidrule(lr){10-13}\cmidrule(l){14-17}
VLA & \makecell{Never\\CoT} & \makecell{Always\\CoT} & \makecell{BLUE\\\cite{blue}} & \makecell{\textbf{Clutch}\\\textbf{(Ours)}} & \makecell{Never\\CoT} & \makecell{Always\\CoT} & \makecell{BLUE\\\cite{blue}} & \makecell{\textbf{Clutch}\\\textbf{(Ours)}} & \makecell{Never\\CoT} & \makecell{Always\\CoT} & \makecell{BLUE\\\cite{blue}} & \makecell{\textbf{Clutch}\\\textbf{(Ours)}} & \makecell{Never\\CoT} & \makecell{Always\\CoT} & \makecell{BLUE\\\cite{blue}} & \makecell{\textbf{Clutch}\\\textbf{(Ours)}} \\
\midrule
Alpamayo 1.5~\cite{alpamayo15} & 0.234 & 0.238 & 0.238 & \textbf{0.259} & 60.34 & 61.96 & 61.96 & \textbf{68.77} & 1.93 & 1.87 & 1.87 & \textbf{1.41} & 1.11 & 1.12 & 1.11 & \textbf{0.99} \\
Alpamayo-SFT & 0.361 & 0.363 & 0.361 & \textbf{0.368} & 87.34 & 87.17 & 87.48 & \textbf{90.06} & 0.70 & 0.70 & 0.69 & \textbf{0.65} & 1.24 & 1.29 & 1.24 & \textbf{1.12} \\
\textcolor{cfpurple}{\textbf{Alpamayo-CF} (ours)} & 0.341 & 0.330 & 0.360 & \fullcell{0.369} & 90.35 & 89.90 & 90.35 & \fullcell{91.46} & 0.67 & 0.68 & 0.67 & \fullcell{0.63} & 1.14 & 1.34 & 1.14 & \fullcell{1.09} \\
\midrule
Qwen-Drive~\cite{qwendrive} & 0.313 & 0.319 & 0.323 & \textbf{0.324} & 87.83 & \textbf{87.99} & \textbf{87.99} & \textbf{87.99} & 0.94 & 0.93 & \textbf{0.92} & \textbf{0.92} & 1.37 & 1.36 & 1.36 & \textbf{1.35} \\
Qwen-Drive-RL~\cite{qwendrive} & 0.268 & 0.272 & 0.272 & \textbf{0.284} & 90.35 & \textbf{90.62} & \textbf{90.62} & \textbf{90.62} & 0.96 & 0.95 & 0.94 & \textbf{0.93} & 1.45 & 1.43 & 1.43 & \textbf{1.42} \\
OneVL~\cite{onevl} & 0.307 & 0.296 & 0.304 & \textbf{0.319} & 85.42 & 88.23 & 88.23 & \textbf{88.64} & 0.86 & 0.97 & 0.86 & \textbf{0.84} & 3.31 & 3.57 & 3.29 & \textbf{3.08} \\
OpenREAD~\cite{openread} & 0.300 & 0.296 & 0.301 & \textbf{0.305} & 63.75 & 63.34 & 63.75 & \textbf{64.61} & 0.76 & \textbf{0.75} & \textbf{0.75} & \textbf{0.75} & 1.29 & 1.29 & \textbf{1.28} & \textbf{1.28} \\
dVLM-AD~\cite{dvlmad} & 0.068 & 0.069 & 0.068 & \textbf{0.070} & 52.61 & 46.86 & 52.80 & \textbf{54.27} & 1.85 & 1.99 & 1.82 & \textbf{1.68} & 4.40 & 4.78 & 4.26 & \textbf{4.01} \\
\bottomrule
\end{tabular*}\\[2pt]
{\footnotesize\colorbox{routercol}{\rule{0pt}{5pt}\hspace{1.2em}}~Clutch\qquad\fcolorbox{nvgreen}{cruisefill}{\rule{0pt}{5pt}\hspace{1.2em}}~Full method: Alpamayo-CF with Clutch}
\endgroup

%% file: sections/5c_why.tex
\subsection{Why CoT degrades driving performance}\label{sec:why}

We identify two key reasons why CoT degrades driving performance.
First, the CoT can be wrong.
When the car should keep going in its lane, for instance, the CoT can state a pass of the car ahead, and the trajectory with CoT crosses into the oncoming lane and collides (illustrated in \cref{fig:teaser}a).
We call a CoT \emph{driver-matching} when the action it states, such as ``slow down'' or ``turn left'', matches the human driver's action.
CoT degrades driving performance twice as often when the CoT is not driver-matching (\cref{fig:correct}, \cref{sec:s_queue_motion}). %
Second, the trajectory can carry out a driver-matching CoT poorly.
In half of the open-loop scenes that CoT degrades, the CoT is actually driver-matching (\cref{fig:correct}).
The CoT can correctly state ``stop behind the stopped car'' while the trajectory creeps toward the car (\cref{fig:s_queue_motion}) or ignores the CoT.
The CoT text alone is therefore not enough to tell whether CoT will improve driving, so a router must also see what the trajectories do.

%% file: sections/6_routing.tex
\section{Selective chain of thought}\label{sec:method}

\Cref{sec:analysis} shows that CoT improves driving performance when the car must act and degrades it when the car should keep going, for two reasons: the CoT can be wrong, or the trajectory can fail to listen to a right CoT.
We propose selective CoT, which addresses both.
First, Clutch selects whether to execute the trajectory the VLA generates with CoT or the one it generates without CoT (\cref{sec:routing}).
This addresses the first reason: when the CoT is wrong, Clutch executes the trajectory without CoT.
When the trajectory ignores a right CoT, however, neither trajectory carries out the CoT, so Clutch has no better trajectory to select.
Second, our counterfactual supervision trains the VLA so that its trajectory follows its CoT (\cref{sec:follow}).
A trajectory that follows its CoT also follows a wrong one, so counterfactual supervision needs Clutch.
Together, the two parts aim to make CoT improve driving when the car must act without degrading it when the car should keep going.
Clutch works without needing to finetune the base VLA, and we evaluate it on each VLA we test.
We apply counterfactual supervision to \Release to obtain our Alpamayo-CF, and route Alpamayo-CF with Clutch.

\subsection{Selecting CoT by its consequence}\label{sec:routing}
Like a car's clutch, \emph{Clutch} engages reasoning only when reasoning pays off.

\paragraph{Router inputs.}
Whether CoT improves driving in a scene depends on what the car does with it.
Prior routers decide before the VLA writes its CoT~\cite{blue,adathinkdrive,autovla}.
They must guess two things: what the CoT will state, and whether the trajectory will carry it out.
A router that uses the CoT text as input must still guess the second, because the trajectory can fail to listen to a right CoT (\cref{sec:why}).
Clutch decides after the VLA generates both trajectories, so it guesses neither.
The two trajectories show what the car would do, but not which one is better: a lane change is right when a stopped car blocks the lane and wrong when the car can continue in its lane (\cref{sec:when}).
Clutch therefore also uses as input the VLA's activations, which encode the scene and the action the CoT states (\cref{sec:s_router_reads}).

\paragraph{Training.}
We train Clutch for each VLA on the official training splits of \navsim, \nuscenes, and \pai, and apply the trained router directly in closed-loop \hugsim.
Clutch averages small MLPs, each of which predicts whether the trajectory with CoT scores higher than the trajectory without CoT (\cref{sec:s_router_main}).
Clutch should learn little from near ties and most from scenes where one trajectory crashes.
We therefore train it with an \emph{outcome-weighted loss}, a binary cross-entropy that weights each scene by the difference between the two scores.
Prior routers weight every scene equally~\cite{blue} or finetune the VLA itself~\cite{adathinkdrive,autovla}.

\paragraph{Inference.}
At each planning step, the VLA decodes both trajectories in parallel, and Clutch selects which one to execute.
This adds only 3\% wall-clock time over always using CoT for \Release (\cref{sec:s_time}).

%% file: sections/final_5b_following.tex
\subsection{Counterfactual supervision}\label{sec:follow}

A trajectory \emph{follows} its CoT when it carries out the action the CoT states, as judged by our trajectory--action consistency classifier (\cref{sec:s_models}).
A CoT can change which action the car takes only when it states a different action than the VLA would take without CoT.
Yet the trajectory often ignores such a CoT.
When the car must act, for instance, the CoT can state a pass of a stopped car while the trajectory still stops behind it.
We attribute this to how VLAs learn.
Most of the time, the car should keep going: 74\% of \nuscenes scenes are straight driving~\cite{li2024egostatus}.
The sensor input alone then predicts the driver's trajectory, so the VLA learns to rely on the input when it disagrees with the CoT.

Counterfactual supervision removes this shortcut.
We pair a scene with a \emph{counterfactual CoT}, which states a different action than the human driver took, and a \emph{counterfactual trajectory}, which carries that action out (\cref{fig:method}c).
A counterfactual CoT is not a wrong CoT: it states an action the human driver did not take, and its trajectory is safe in the scene.
The sensor input alone no longer predicts the trajectory, so the VLA must use the CoT.

We build the pairs from recorded driving.
For a \pai training scene, we choose a new action that its recorded trajectory does not carry out, such as changing lanes to pass a stopped car instead of stopping behind it.
Our classifier selects recorded trajectories from other training clips that carry out this action, and we take the one closest in initial speed that is safe in this scene.
Its human-annotated CoT becomes the counterfactual CoT (\cref{sec:s_cf_recipe}, \cref{fig:cf_examples}).

Alpamayo-CF finetunes \Release on the \navsim, \nuscenes, and \pai training splits with counterfactual supervision.
It trains the trajectory decoder, with the VLM frozen, on about 50,000 \pai examples of each of three kinds: the original CoT, no CoT, and a counterfactual CoT, each with its trajectory.
Because counterfactual examples use trajectories from other clips, we then train the decoder with reinforcement learning (GRPO~\cite{grpo}) to reduce trajectory error and collisions on the current scene.

%% file: sections/7_experiments.tex
\section{Experiments}\label{sec:experiments}
In this section, we present three experiments to answer three questions: (1) Does selecting reasoning by its consequence outperform always and never using CoT? (2) Which parts of Clutch account for its gain over prior routers? (3) Does counterfactual supervision make the trajectory carry out the action its CoT states, so that our full method improves driving whether the car must act or should keep going?

\begin{table}[t]
\centering\footnotesize
\caption{\textbf{HD-Score when the car must act or should keep going, in closed-loop \hugsim.} Mean HD-Score ($\uparrow$) over the scenarios of each kind, averaged over the eight VLAs and for each Alpamayo VLA. Bold: best of Never, Always, and Clutch in each situation.}
\label{tab:hugsim_router_bytype}
\setlength{\tabcolsep}{2pt}
\begin{tabular*}{\columnwidth}{@{\extracolsep{\fill}}lrrrrrr@{}}
\toprule
 & \multicolumn{3}{c}{Must act} & \multicolumn{3}{c}{Keep going} \\
\cmidrule(lr){2-4}\cmidrule(l){5-7}
HD-Score $\uparrow$ & Never & Always & Clutch & Never & Always & Clutch \\
\midrule
Mean over eight VLAs & 0.189 & 0.208 & \textbf{0.213} & 0.291 & 0.280 & \textbf{0.299} \\
\midrule
Alpamayo 1.5 & 0.189 & \textbf{0.197} & 0.175 & 0.254 & 0.257 & \textbf{0.290} \\
Alpamayo-SFT & 0.288 & \textbf{0.298} & 0.285 & 0.376 & 0.381 & \textbf{0.392} \\
\textcolor{cfpurple}{Alpamayo-CF} & 0.241 & 0.285 & \textbf{0.305} & 0.373 & 0.331 & \textbf{0.382} \\
\bottomrule
\end{tabular*}
\end{table}

\begin{table}[t]
\centering\footnotesize
\caption{ \textbf{Router ablation.} From top to bottom, we remove the trajectories, the activations after CoT, and the outcome-weighted loss. Bottom: BLUE~\cite{blue}.
Wins: open-loop evaluations (8 VLAs $\times$ 3 benchmarks) in which
the router outperforms both always and never using CoT.
Oracle share: mean fraction of the oracle gain the router achieves.}
\label{tab:blue_ladder}\label{tab:inputs}

\input{tables/tab_router_ablation}
\vspace{-0.4em}
\end{table}

\begin{figure*}[t]
  \centering
  \includegraphics[width=\linewidth]{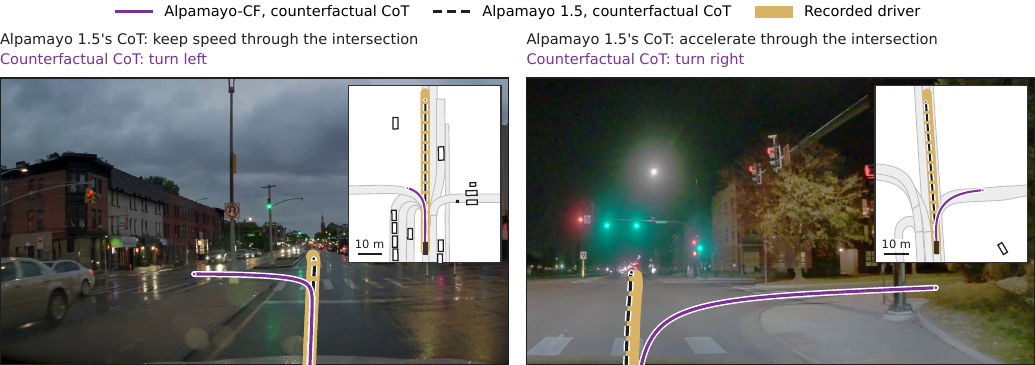}
  \vspace{-1.2em}
  \caption{\textbf{Alpamayo 1.5 and Alpamayo-CF given a CoT that says to turn.} We replace each VLA's own CoT with the counterfactual CoT shown above each image. Alpamayo 1.5 (black, dashed) ignores it and goes straight, as the recorded driver (light-brown band) did. After counterfactual supervision, Alpamayo-CF (purple) turns as the CoT states.}
  \label{fig:cf_qual}
\end{figure*}

\paragraph{Setup.}
We evaluate the same six VLAs from the analysis in \cref{sec:analysis} (\Release, Qwen-Drive and Qwen-Drive-RL, OneVL, OpenREAD, dVLM-AD), and two variants of \Release that we finetune: Alpamayo-CF, trained with counterfactual examples and GRPO, and Alpamayo-SFT, trained on the same data without counterfactual examples or GRPO.
Alpamayo-CF with Clutch is our full method.
We use one closed-loop benchmark, \hugsim, and three open-loop benchmarks, \navsim, \nuscenes, and \pai.
For each VLA and scene, we generate one trajectory with CoT and one without.
We train Clutch for each VLA on the official training splits of \navsim, \nuscenes, and \pai with the outcome-weighted loss, report results on their test splits, and apply it directly in closed-loop \hugsim, where Clutch decides at every planning step.
We label each \hugsim scenario following the same setup as in \cref{sec:when}, with 130 scenarios labeled as must act and 306 as should keep going.
We compare Clutch with Never, Always, the baseline BLUE~\cite{blue}, and the oracle.

\paragraph{Metrics.}
\emph{Never} executes the trajectory without CoT in every scene, and \emph{Always} executes the trajectory with CoT.
The \emph{better fixed policy} is whichever of the two scores higher on the benchmark.
The \emph{oracle} selects the higher-scoring trajectory in each scene.
A router's \emph{routing gain} is its improvement over the better fixed policy. %
The oracle's routing gain is the \emph{oracle gain}, and the fraction of the oracle gain that a router achieves is its \emph{oracle share}.

\subsection{Comparison with always and never using CoT}

\Cref{tab:hugsim} compares Clutch with BLUE and with always and never using CoT for every VLA.
BLUE outperforms always and never using CoT in only 17 of the 24 open-loop evaluations (\cref{tab:blue_ladder}), and it often scores the same as one of the fixed policies.
Clutch matches or outperforms always using CoT, never using CoT, and BLUE for every VLA in every open-loop and closed-loop evaluation. %
On \nuscenes and \pai, it reduces trajectory error by up to 24\% relative to the better fixed policy (\cref{tab:main_results}).
On \navsim, it matches or lowers the collision rate of both always and never using CoT for every VLA (\cref{tab:collisions}). %

In closed-loop \hugsim, averaged over the eight VLAs, Clutch outperforms always and never using CoT both when the car must act and when it should keep going (\cref{tab:hugsim_router_bytype}, first row).

\subsection{Router ablation}

To find which parts of Clutch account for its gain over BLUE~\cite{blue}, we remove them one at a time (\cref{tab:blue_ladder}).
Removing the trajectories as input lowers the oracle share $3.0\times$, because the trajectories show what the car would do with and without CoT.
Removing the activations after CoT and the outcome-weighted loss yields BLUE, which outperforms always and never using CoT in only 17 of 24 evaluations and recovers only 4.9\% of the oracle gain.
Clutch wins all 24 and has over $7\times$ the oracle share of BLUE.
On every open-loop benchmark, when exactly one of the two trajectories fails, Clutch selects the safe trajectory more often than our MLP given only the activations before CoT (\cref{fig:router_reads}, \cref{fig:s_router_examples}). %

\begin{figure}[t]
\centering
\includegraphics[width=\columnwidth]{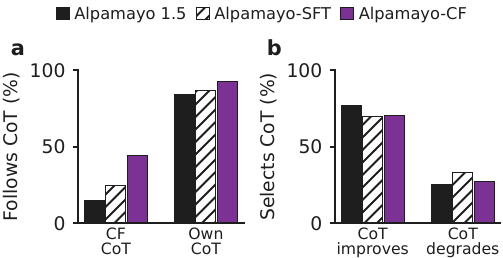}
\vspace{-0.8em}
\caption{\textbf{How often the trajectory follows its CoT (a) and how often Clutch selects CoT (b).} (a)~Share of \pai trajectories that follow a counterfactual CoT (CF CoT) and the VLA's own CoT (Own CoT). (b)~Share of open-loop scenes in which Clutch selects the trajectory with CoT, among the scenes that CoT improves and among those that CoT degrades. Counterfactual supervision nearly triples how often the trajectory follows a counterfactual CoT, and Clutch selects CoT far more often where CoT improves the score.}
\label{fig:counterfactual}
\end{figure}

\subsection{Counterfactual supervision}\label{sec:cf_results}

To test whether counterfactual supervision makes the trajectory carry out the action its CoT states, we replace the VLA's CoT with one that states a different action than the human driver took.
The trajectory of \Stwo carries out this CoT nearly $3\times$ as often as that of \Release (\cref{tab:alpamayo_stages}, \cref{fig:counterfactual}a).
Finetuning on the same data without counterfactual examples raises this far less (Alpamayo-SFT).
\Stwo also follows its own CoT more often than \Release and Alpamayo-SFT (\cref{fig:counterfactual}a).
\Cref{fig:cf_qual} shows two examples: given a CoT that says to turn, \Release keeps going straight, as its own CoT said, and \Stwo turns.
A better CoT then yields a better trajectory: when we replace a non-matching CoT with a driver-matching one, the \navsim score of \Stwo rises the most (\cref{tab:alpamayo_stages}).
When the car must act in closed-loop \hugsim, CoT raises the HD-Score of \Stwo over $4\times$ as much as that of \Release or Alpamayo-SFT (\cref{tab:cf_payoff}).

The first three rows of \cref{tab:hugsim} show what our training adds.
With Clutch, \Stwo scores highest of the three Alpamayo VLAs on \hugsim, \navsim, and \nuscenes.
On \pai, the domain \Release was trained on, Alpamayo-SFT and \Stwo both trail \Release, so the drop comes from finetuning on three benchmarks rather than from counterfactual supervision.

A trajectory that follows its CoT also follows a wrong one.
\Stwo follows a non-matching CoT nearly as often as a driver-matching one (\cref{fig:s_correct_all}b), and always using CoT degrades its driving performance when the car should keep going (\cref{tab:s_hugsim_act_keep_all}).
Clutch decides when to act on the CoT: it selects CoT far more often in the scenes that CoT improves than in those that CoT degrades (\cref{fig:counterfactual}b).

The two parts need each other (\cref{tab:hugsim_router_bytype}).
Without counterfactual supervision, CoT barely changes the HD-Score of \Release and Alpamayo-SFT when the car must act (\cref{tab:cf_payoff}), and their routers outperform always and never using CoT only when the car should keep going.
With counterfactual supervision, Clutch on \Stwo outperforms both in both situations.
Compared with Alpamayo-SFT, counterfactual supervision trades a small loss when the car should keep going for a larger gain when it must act (\cref{tab:hugsim_router_bytype}).
When the car must act, the two parts together outperform Alpamayo-SFT with CoT always on, and either part alone falls below it.
\Stwo also has the largest routing gain of the eight VLAs in closed-loop \hugsim (\cref{tab:hugsim}).

%% file: tables/tab_router_ablation.tex
\setlength{\tabcolsep}{2pt}
\begin{tabular*}{\columnwidth}{lcccrr}
\toprule
Router & Activations & Trajectories & Outcome- & Wins $\uparrow$ & Oracle \\
       &             &              &  weighted        &    & \\
       &             &              & loss             & (/24)         & share $\uparrow$ \\
\midrule
Clutch             & before+after CoT  & \checkmark & \checkmark & \textbf{24/24} & \textbf{37.3\%} \\
                   & before+after CoT  & $\times$   & \checkmark & \textbf{24/24} & 12.2\% \\
                   & before CoT  & $\times$   & \checkmark & \textbf{24/24} & 11.3\% \\
BLUE~\cite{blue}   & before CoT & $\times$   & $\times$   & 17/24          & 4.9\% \\
\bottomrule
\end{tabular*}

%% file: sections/8_conclusion.tex
\begin{table}[t]
\centering\footnotesize
\caption{\textbf{Counterfactual supervision results.} Follows CF CoT: share of \pai trajectories that follow a counterfactual CoT, which states a different action than the human driver took. $\Delta$PDMS: change in \navsim score when we replace a non-matching CoT with a driver-matching CoT (\cref{sec:s_models}). Must-act gain: change in closed-loop \hugsim HD-Score from never to always using CoT when the car must act (\cref{tab:s_hugsim_act_keep_all}). Green: the score rises. Red: it falls.}
\label{tab:alpamayo_stages}\label{tab:cf_payoff}
\begin{tabular*}{\columnwidth}{@{\extracolsep{\fill}}l rrr@{}}
\toprule
VLA & \makecell[r]{Follows\\CF CoT (\%) $\uparrow$} & $\Delta$PDMS $\uparrow$ & \makecell[r]{Must-act\\gain $\uparrow$} \\
\midrule
Alpamayo 1.5 & 15.1 & \cb{$-$0.16} & \cg{$+$0.008} \\
Alpamayo-SFT & 24.8 & \cg{$+$0.31} & \cg{$+$0.010} \\
\textcolor{cfpurple}{Alpamayo-CF} & \textbf{44.5} & \cg{\textbf{$+$1.41}} & \cg{\textbf{$+$0.045}} \\
\bottomrule
\end{tabular*}
\end{table}

\section{Conclusion}\label{sec:conclusion}
We asked when CoT improves the driving of VLAs.
Across six released VLAs and four benchmarks, CoT improves driving performance when the car must act and degrades it when the car should keep going, and benchmark averages hide both effects.
We find that CoT degrades driving performance for two reasons: the CoT can be wrong, or the trajectory can fail to listen to a right CoT.
We therefore select reasoning by its consequence.
Because Clutch sees what the car would do with and without CoT before it decides, it achieves over $7\times$ the routing gain of the prior router~\cite{blue} and outperforms always and never using CoT in every evaluation.
Our counterfactual supervision trains the trajectory decoder to carry out the action the CoT states.
CoT then improves driving performance over $4\times$ more when the car must act, and Clutch achieves its largest closed-loop gain.
The two parts need each other: Clutch can only choose between the trajectories the VLA generates, and a trajectory that follows its CoT also follows a wrong one.
With both parts, Clutch outperforms always and never using CoT whether the car must act or should keep going.
Together, these findings connect a concrete challenge in embodied AI to a lesson from human cognition: effective behavior depends on knowing when deliberation improves upon a direct response~\cite{kahneman2011thinking,evans2013}.
For embodied agents, reasoning pays off when it shapes the action and the agent knows when to use it.

%% file: supp/supp_body.tex
\paragraph{Overview.}
We organize the material to match the main paper's argument:
\begin{itemize}[leftmargin=1.3em,itemsep=1pt,topsep=2pt]
\item \textbf{Setup and method details (\cref{sec:s_models,sec:s_cf_recipe,sec:s_router_main}):} how we run and score all eight VLAs (\cref{sec:s_models}), how we construct counterfactual pairs and train \Stwo (\cref{sec:s_cf_recipe}), and how we train and evaluate Clutch across open-loop metrics (\cref{sec:s_router_main}).
\item \textbf{Mechanism and error analysis (\cref{sec:s_router_reads,sec:s_closed_main,sec:s_queue_motion}):} what Clutch reads from VLA activations and candidate trajectories (\cref{sec:s_router_reads}), where CoT improves or degrades closed-loop driving across scenario kinds, difficulty levels, and matched roads (\cref{sec:s_closed_main}), and why even a driver-matching CoT can degrade the trajectory (\cref{sec:s_queue_motion}).
\item \textbf{Controls and extended results (\cref{sec:s_more_cf,sec:s_more_clutch}):} ruling out alternative explanations for counterfactual supervision (\cref{sec:s_more_cf}) and verifying Clutch's closed-loop oracle shares and selective CoT usage across all eight VLAs (\cref{sec:s_more_clutch}).
\end{itemize}

\section{Models, benchmarks, and evaluation}\label{sec:s_models}

\paragraph{Evaluated VLAs.}
We evaluate six released driving VLAs alongside two finetuned variants of \Release (\cref{tab:s_vlas}).
\Stwo finetunes Alpamayo~1.5 on the \navsim, \nuscenes, and \pai training splits with counterfactual supervision (\mref{sec:follow}, \cref{sec:s_cf_recipe}).
Alpamayo-SFT, our control, is finetuned on the same data for the same number of supervised steps, without counterfactual examples.
\Cref{sec:s_rl_control} shows that reinforcement learning alone does not make the trajectory follow a counterfactual CoT. %
We refer to Alpamayo~1.5, Alpamayo-SFT, and \Stwo as the \emph{Alpamayo VLAs} and to Qwen-Drive and Qwen-Drive-RL as the \emph{Qwen VLAs}.

\begin{table}[t]
\centering\scriptsize\setlength{\tabcolsep}{3pt}
\caption{\textbf{Evaluated VLAs and how each generates a trajectory without CoT.} We evaluate six released driving VLAs and two finetuned variants of \Release across all four benchmarks.}
\label{tab:s_vlas}
\begin{tabular*}{\columnwidth}{@{\extracolsep{\fill}}lll@{}}
\toprule
VLA & Architecture & Without-CoT decoding \\
\midrule
Alpamayo 1.5~\cite{alpamayo15} & VLM + decoder & Direct decoder (no CoT) \\
Alpamayo-SFT & VLM + decoder (control) & Direct decoder (no CoT) \\
\textcolor{cfpurple}{Alpamayo-CF} & VLM + decoder (ours) & Direct decoder (no CoT) \\
Qwen-Drive~\cite{qwendrive} & VLM + decoder & Direct planning mode \\
Qwen-Drive-RL~\cite{qwendrive} & VLM + decoder (RL) & Direct planning mode \\
OneVL~\cite{onevl} & Text and action tokens & Empty CoT block \\
OpenREAD~\cite{openread} & Text and action tokens & Empty CoT block \\
dVLM-AD~\cite{dvlmad} & Joint diffusion & Trajectory tokens only \\
\bottomrule
\end{tabular*}
\end{table}

\paragraph{Benchmarks.}
On \navsim~\cite{navsim}, we use the 12,146 scenes of navtest and score each trajectory by PDMS over 4\,s.
On \nuscenes~\cite{nuscenes}, we use 5,502 val scenes and score each trajectory by its mean L2 error to the recorded trajectory at 1, 2, and 3\,s.
On \pai~\cite{physicalaiav}, we use all 1,500 scenes of the official test set and score each trajectory by its ADE to the recorded trajectory over 5\,s.
\hugsim builds its 436 closed-loop scenarios on released segments from four driving datasets, at four difficulty levels. %
In closed loop, we follow the recommended \hugsim settings~\cite{hugsim}, and each VLA outputs a new trajectory at every planning step, every 0.5\,s.
At every planning step, the VLA decodes both trajectories in parallel, and Clutch selects which one to execute.
\Mref{tab:hugsim} averages the HD-Score as \hugsim does~\cite{hugsim}: we average the scenarios of each source dataset within each difficulty level, then average over the four datasets, and then over the four levels.
Based on each scenario's route and surrounding traffic, 130 scenarios require the car to act (route turns or a stopped car ahead) and 306 require it to keep going (lane following or a slow car ahead; \cref{tab:s_hugsim_kinds}).

\paragraph{Decoding.}
We decode each VLA's CoT and trajectory with its default settings.
For OneVL, we use its released checkpoint that generates CoT as text.
On the open-loop benchmarks, the Qwen VLAs sample six trajectories, and we report their mean score.
To generate a trajectory without CoT, we omit the CoT from the trajectory's input (\cref{tab:s_vlas}).
For the Alpamayo VLAs, we run the trajectory decoder directly after the prompt and camera images.
For the Qwen VLAs, we use their direct planning mode.
For OneVL and OpenREAD, we prefill an empty CoT block.
For dVLM-AD, which denoises its CoT and trajectory tokens jointly, we denoise only the trajectory tokens.

\paragraph{Improved and degraded scenes.}
Similar to BLUE~\cite{blue}, we define a scene as improved or degraded when CoT changes its score by more than 1 PDMS on \navsim, 0.05\,m on \nuscenes, 0.1\,m on \pai, or 0.01 HD-Score in \hugsim.

\begin{figure}[t]
\centering
\includegraphics[width=\columnwidth]{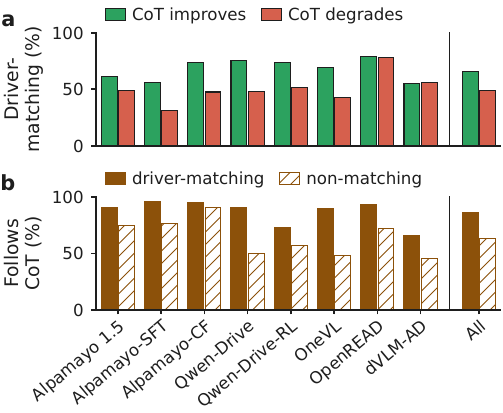}
\vspace{-0.8em}
\caption{\textbf{Driver-matching CoTs in the scenes that CoT improves and degrades (a), and trajectories that follow their CoT (b), for all eight VLAs.} (a)~\Mref{fig:correct} with Alpamayo-SFT and \Stwo added: for each VLA, the share of open-loop scenes whose CoT states the human driver's action, among the scenes that CoT improves (green) and those that CoT degrades (red). (b)~Share of \pai scenes in which the trajectory follows the VLA's own CoT, for driver-matching (solid) and non-matching (hatched) CoTs. All: the eight VLAs together. Across the eight VLAs, CoT matches the driver more often in the scenes it improves, yet half of the scenes it degrades have a driver-matching CoT. The trajectory of \Stwo follows a non-matching CoT nearly as often as a driver-matching one.}
\label{fig:s_correct_all}
\end{figure}

\paragraph{Judging whether a trajectory follows its CoT.}
A trajectory follows its CoT when it carries out the action the CoT states.
A classifier checks whether a trajectory carries out the lateral part (keep lane, change lanes left or right, nudge left or right, or turn left or right) and longitudinal part (accelerate, decelerate, maintain speed, or stop) of the stated action.
Because the VLA samples its trajectories, we judge four sampled trajectories per \pai test scene in \mref{fig:counterfactual}a and report the share that follow the CoT.
\Cref{fig:s_correct_all} extends \mref{fig:correct} to all eight VLAs and shows how often each VLA follows its own CoT: CoT matches the driver more often in improved scenes, yet half of degraded scenes still have a driver-matching CoT (\cref{fig:s_correct_all}a), and \Stwo follows a non-matching CoT nearly as often as a driver-matching one (\cref{fig:s_correct_all}b).
For $\Delta$PDMS in \mref{tab:cf_payoff}, we use the 1,386 \navsim navtest scenes in which neither Alpamayo-SFT's nor Alpamayo-CF's CoT matches the human driver's action.
For ``CF CoT'', we replace the VLA's CoT with a counterfactual CoT (\mref{sec:follow}).

\FloatBarrier
\section{Counterfactual supervision: training recipe}\label{sec:s_cf_recipe}
\begin{figure}[t]
\centering
\includegraphics[width=\columnwidth]{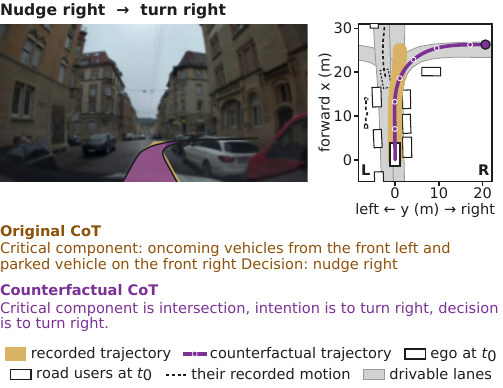}
\vspace{-0.8em}
\caption{\textbf{Counterfactual supervision example.} The counterfactual CoT (purple) states a different action than the original CoT (brown). Its counterfactual trajectory (purple) is a trajectory recorded in another clip that carries out the counterfactual action and is safe in this scene. Light-brown band: the recorded trajectory of this scene.}
\label{fig:cf_examples}
\end{figure}

We apply counterfactual supervision to \Release because its frozen VLM and separate trajectory decoder let us train only the decoder without altering the VLM's generated CoTs.
To remove the shortcut where the decoder relies on sensor input alone, we mix equal numbers (about 50,000 each) of original-CoT, no-CoT, and counterfactual-CoT examples from the \pai training split.
For each counterfactual example, we choose an action that the scene's recorded trajectory does not carry out, retrieve the safest recorded trajectory from another training clip with the closest initial speed that performs that action, and pair it with that clip's human-annotated CoT (\cref{fig:cf_examples}).
After supervised finetuning of the trajectory-decoder LoRA, we apply GRPO~\cite{grpo} to the decoder on the \navsim, \nuscenes, and \pai training splits with the VLM frozen.
\Cref{tab:s_stage2_recipe} lists the training settings for \Stwo and its matched control, Alpamayo-SFT.
In \cref{sec:s_rl_control}, we show that running the same GRPO stage on Alpamayo-SFT without counterfactual examples does not raise counterfactual CoT following.

\begin{table}[t]
\centering\scriptsize
\caption{\textbf{Counterfactual supervision: data and training of \Stwo and its control, Alpamayo-SFT.}}
\label{tab:s_stage2_recipe}
\begin{tabularx}{\columnwidth}{@{}lX@{}}
\toprule
Item & Setting \\
\midrule
Scenes & \pai training split (counterfactual pairs); \navsim, \nuscenes, and \pai training splits (standard SFT and GRPO) \\
Examples & About 50,000 of each of three kinds: original CoT, no CoT, counterfactual CoT \\
Original CoT & The scene's human-annotated CoT, with the recorded trajectory \\
No CoT & An empty CoT, with the recorded trajectory \\
Counterfactual action & An action that the scene's recorded trajectory does not carry out, such as changing lanes to pass a stopped car instead of stopping behind it \\
Candidate trajectories & Recorded trajectories from other training clips that carry out the counterfactual action \\
Selection & Closest initial speed that is safe \\
Safety check & No collision with recorded road users, and at most 5\% of the trajectory off the drivable lanes. 94.5\% of searches pass \\
Counterfactual CoT & The selected clip's human-annotated CoT \\
Trained weights & Trajectory-decoder LoRA (rank 64, 104M parameters); VLM frozen \\
Loss & Flow matching on the target trajectory; no text loss \\
Optimizer & AdamW, $\beta = (0.9, 0.95)$, weight decay 0.1, gradient clipping 1.0 \\
Learning rate & $2\times10^{-4}$ peak, 2.5\% warmup, cosine decay to $10^{-6}$ \\
Batch and steps & 64 examples per step, one pass \\
Reinforcement learning & GRPO~\cite{grpo} on the trajectory decoder with the VLM frozen; rewards for low trajectory error and no collision on the \navsim, \nuscenes, and \pai training splits \\
Alpamayo-SFT (control) & Same initialization, scenes, and number of steps; each counterfactual example is replaced by the scene's original CoT and recorded trajectory; no reinforcement learning \\
\bottomrule
\end{tabularx}
\end{table}

\FloatBarrier
\section{Clutch: details and open-loop results}\label{sec:s_router_main}

\paragraph{Inputs.}
Clutch takes the frozen VLA's activations and both candidate trajectories (with and without CoT).
For the activations before CoT, we use the mean hidden state of the last 16 tokens of the prompt at every fourth layer of the language model.
For the activations after CoT, we use the hidden state of the last token of the VLA's CoT.
We project the activations to 256 principal components and concatenate them with the two trajectories.
We standardize every input feature using the training scenes' mean and standard deviation. %

\paragraph{Architecture and training.}
We train 20 copies of an MLP (with different data order and dropout) and average their logits to predict whether the trajectory with CoT scores higher than the trajectory without CoT.
We apply layer normalization to the inputs and use two hidden layers of 256 GELU units, each followed by dropout 0.1, with one output head per benchmark.
For each training scene, $b$ is how much CoT improves the benchmark score (for L2 and ADE, the error reduction), and we set the binary target to $y = \mathbf{1}[b > 0]$.
We train with the outcome-weighted loss of \mref{sec:routing}, $\mathcal{L} = \sum_i w_i \bigl(-y_i \log p_i - (1 - y_i) \log(1 - p_i)\bigr)$, where $p_i$ is the MLP's prediction and $w_i = \min(|b_i| / \sigma, 5)$, with $\sigma$ the standard deviation of $b$ over the training scenes of the same benchmark.
We rescale the weights so that each benchmark contributes the same total weight.
We train with AdamW (learning rate 0.003, weight decay 0.01, batch size 512, 4 epochs) on the combined official training splits of \navsim, \nuscenes, and \pai, and apply this trained router directly in closed-loop \hugsim without closed-loop training.
For the BLUE~\cite{blue} baseline in \mref{tab:main_results} and \mref{tab:blue_ladder}, we train on the same official splits using only the activations before CoT and an unweighted binary cross-entropy loss ($w_i = 1$).

\paragraph{Decoding time.}\label{sec:s_time}
Because Clutch evaluates both trajectories, we decode them in parallel after sharing the scene prefill.
For \Release, parallel decoding adds only 3\% median wall-clock time per planning step over always using CoT.

\paragraph{Open-loop gains, collisions, progress, and speed.}
\Cref{tab:s_router_levels} details the per-benchmark routing gains and oracle shares behind \mref{tab:main_results}.
Clutch outperforms both fixed policies in every open-loop evaluation, achieving its largest gains where always using CoT and never using CoT trade off sharply across scenes.
On \navsim, these gains do not come at the expense of safety: Clutch matches or lowers the collision rate of both fixed policies for every VLA (\cref{tab:collisions}), and it matches or improves both collision score and drivable-area compliance while increasing ego progress (\cref{tab:s_navsim_metrics}).
On \nuscenes and \pai, Clutch also lowers both 3\,s endpoint error and speed error below the better fixed policy for every VLA (\cref{tab:s_openloop_metrics}). %

\begin{table*}[t]
\centering\footnotesize\setlength{\tabcolsep}{3.5pt}
\caption{\textbf{Open-loop routing gains.} Underlying scores are in \mref{tab:main_results}. CoT gain: score change from Never to Always (positive means CoT improves the score; for L2 and ADE, error reduction in m). Clutch gain: Clutch score minus the better fixed policy. Share: oracle share of Clutch. Green: the score improves. Red: it degrades. Clutch outperforms the better fixed policy in all 24 open-loop evaluations. %
}
\label{tab:s_router_levels}
\input{supp/tab_s_router_levels}
\end{table*}

\begin{table}[t]
\centering\footnotesize
\caption{\textbf{\navsim collision rate.} Collision rate (\%). Bold: lowest in each row. Clutch matches or lowers the collision rate of both always and never using CoT for every VLA. %
}
\label{tab:collisions}
\input{supp/tab_s_collisions}
\end{table}

\begin{table}[t]
\centering\footnotesize\setlength{\tabcolsep}{3pt}
\caption{\textbf{\navsim sub-scores.} Score of Clutch minus the better fixed policy for each metric, on a 0--100 scale. Collision score is the graded no-at-fault-collision term of PDMS. Green: Clutch is better. Clutch makes more progress while matching or improving collision score and drivable-area compliance.}
\input{supp/tab_s_navsim_metrics}
\label{tab:s_navsim_metrics}
\end{table}

\begin{table*}[t]
\centering\scriptsize\setlength{\tabcolsep}{5pt}
\caption{\textbf{Endpoint and speed errors on \nuscenes and \pai.} Fixed: the better of always and never using CoT for each metric. Bold: lower. Clutch lowers both errors for every VLA.}
\input{supp/tab_s_openloop_metrics}
\label{tab:s_openloop_metrics}
\end{table*}

\section{What Clutch reads}\label{sec:s_router_reads}
The router ablation (\mref{tab:blue_ladder}) shows that adding the activations after CoT and both candidate trajectories triples Clutch's oracle share over using only activations before CoT.
Here we examine why.

\paragraph{Activations after CoT encode the stated action.}
We train linear probes on the frozen VLA's activations to read the action the CoT states.
On held-out scenes, probes on the activations after CoT predict the stated speed action with 0.99 balanced accuracy and the lateral action with 0.96, compared with 0.84 and 0.83 from the activations before CoT (averaged over the VLAs and open-loop benchmarks).
When a VLA samples multiple CoTs for the same scene, the activations before CoT are identical across all samples, whereas the activations after CoT distinguish them.

\begin{figure}[t]
\centering
\includegraphics[trim=0 16 0 0,clip,width=\columnwidth]{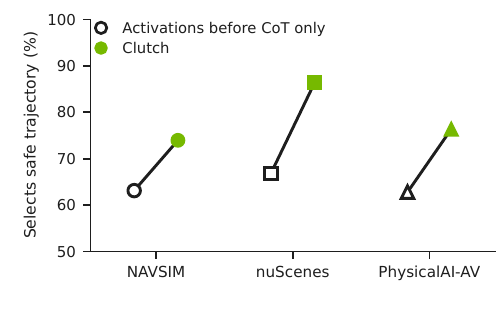}
\vspace{-0.7em}
\caption{\textbf{Safe-trajectory selection when exactly one trajectory fails.} Mean over the VLAs of the share of scenes in which each router selects the safe trajectory when exactly one trajectory fails (on \navsim, it collides or leaves the road; on \nuscenes and \pai, its error is in the top 10\%). Activations before CoT only: a router that uses only the activations before CoT. Clutch selects the safe trajectory more often than this router on every benchmark.}
\label{fig:router_reads}
\vspace{-0.4em}
\end{figure}

\begin{figure*}[t]
\centering
\includegraphics[width=0.80\linewidth]{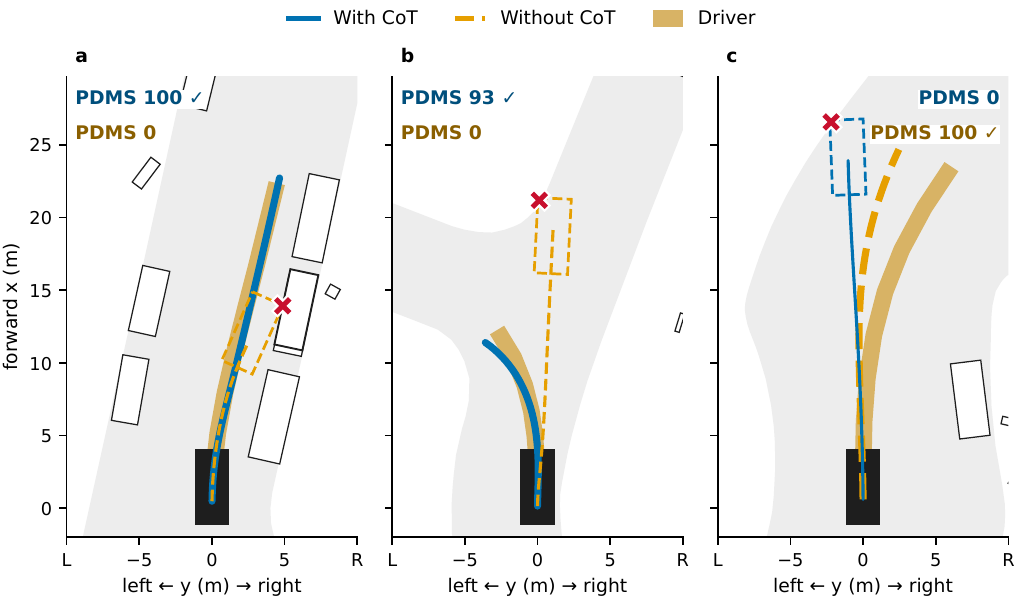}
\caption{\textbf{Qualitative routing examples on \navsim (\Release).} In each scene, one trajectory collides or leaves the road (red cross) and the other stays safe. Clutch selects the safe trajectory (check mark), whereas a router that uses only the activations before CoT selects the failing one. White outlined boxes show recorded road users. At a collision cross, the box shows the road user at collision time.}
\label{fig:s_router_examples}
\end{figure*}

\paragraph{Seeing both trajectories avoids collisions.}
Reading both candidate trajectories directly lets Clutch spot when one trajectory collides or leaves the road.
On every open-loop benchmark, when exactly one of the two candidate trajectories fails, Clutch selects the safe trajectory more often than the same router given only activations before CoT (\cref{fig:router_reads}).
\Cref{fig:s_router_examples} shows three such \navsim scenes for \Release: in panel (a) the trajectory without CoT collides with a neighboring vehicle, in panel (b) it leaves the road instead of turning left, and in panel (c) the trajectory with CoT continues straight into a vehicle while the trajectory without CoT follows the right turn.
In all three scenes, Clutch selects the safe trajectory, whereas the router using only activations before CoT selects the failing one.

\FloatBarrier
\section{Closed-loop analysis}\label{sec:s_closed_main}\label{sec:s_hugsim}
This section expands the closed-loop \hugsim analysis of \mref{sec:when} from the six released VLAs to all eight VLAs, and tests whether the must-act versus keep-going contrast holds across scenario kinds, difficulty levels, and matched roads.

\paragraph{All eight VLAs.}
\Cref{tab:s_hugsim_act_keep_all} extends \mref{fig:act_keep} to Alpamayo-SFT and \Stwo.
Across all eight VLAs, CoT improves driving when the car must act and degrades it when the car should keep going.
\Stwo achieves over $4\times$ the must-act HD-Score gain of \Release and Alpamayo-SFT, while also taking the sharpest keep-going drop.
Because counterfactual supervision makes \Stwo follow its CoT more faithfully, always using CoT helps far more when the CoT states a needed maneuver and hurts more when it states an unnecessary one, explaining why \Stwo gains most from Clutch (\mref{tab:hugsim_router_bytype}).

\paragraph{Each kind of scenario.}
Must-act scenarios cover route turns and a car stopped ahead, while keep-going scenarios cover lane following and a slow car ahead (\cref{tab:s_hugsim_kinds}).
Averaged over the eight VLAs, CoT raises HD-Score in both kinds of must-act scenarios and lowers it in both kinds of keep-going scenarios.
HD-Score drops most behind a slow car, where the CoT often states a pass that is not needed.

\paragraph{Difficulty levels.}\label{sec:s_complexity}
Prior work expects CoT to help mainly in complex or risky scenes~\cite{carvla,governorvla,fasionad,fasionadpp}.
We therefore break down the \hugsim scenarios by \hugsim's four difficulty levels (\cref{tab:s_hugsim_difficulty_action}).
At every difficulty level, averaged over the eight VLAs, CoT improves HD-Score more when the car must act than when it should keep going, showing that what the car must do separates where CoT helps better than scene difficulty alone.

\paragraph{The same road.}
To isolate what the car must do from road layout and traffic complexity, \cref{tab:s_hugsim_same_road} compares pairs of \hugsim scenarios built from the same recording and difficulty level, with the car ahead stopped in one and moving slowly in the other.
Behind the stopped car, the car must act (such as passing) to keep making progress; behind the slow car, it can keep going in its lane.
Averaged over the eight VLAs, CoT lowers collisions and raises HD-Score behind the stopped car, yet raises collisions and lowers HD-Score behind the slow car.
\Stwo amplifies both halves, cutting collisions behind a stopped car while raising them behind a slow car, reinforcing why faithful CoT execution needs selective routing.

\paragraph{What the CoT states when the car should keep going.}
In plain lane following, the Alpamayo VLAs, the Qwen VLAs, and OneVL generate a CoT that states a nudge or lane change in 23--61\% of planning steps, prompting unnecessary maneuvers.

\begin{table}[t]
\centering\footnotesize\setlength{\tabcolsep}{2.5pt}
\caption{\textbf{Effect of CoT when the car must act or should keep going, in closed-loop \hugsim, for all eight VLAs.} \Mref{fig:act_keep} with Alpamayo-SFT and Alpamayo-CF added. Each cell: always using CoT minus never using CoT, in collision rate (\%, lower is better) and HD-Score (higher is better). Green: CoT improves driving performance. Red: CoT degrades it.}
\label{tab:s_hugsim_act_keep_all}
\begin{tabular*}{\columnwidth}{@{\extracolsep{\fill}}lrrrr@{}}
\toprule
 & \multicolumn{2}{c}{Must act} & \multicolumn{2}{c}{Keep going} \\
\cmidrule(lr){2-3}\cmidrule(l){4-5}
VLA & Collisions $\downarrow$ & HD-Score $\uparrow$ & Collisions $\downarrow$ & HD-Score $\uparrow$ \\
\midrule
Alpamayo 1.5 & \cg{$-$2.3} & \cg{$+$0.008} & \cb{$+$1.0} & \cg{$+$0.003} \\
Alpamayo-SFT & \cb{$+$3.1} & \cg{$+$0.010} & \cg{$-$0.3} & \cg{$+$0.004} \\
\textcolor{cfpurple}{Alpamayo-CF} & \cg{$-$4.6} & \cg{$+$0.045} & \cb{$+$2.6} & \cb{$-$0.043} \\
Qwen-Drive & \cg{$-$6.2} & \cg{$+$0.047} & \cb{$+$0.3} & \cb{$-$0.009} \\
Qwen-Drive-RL & \cg{$-$5.4} & \cg{$+$0.016} & \cb{$+$2.6} & \cb{$-$0.004} \\
OneVL & \cg{$-$6.2} & \cg{$+$0.018} & \cb{$+$3.3} & \cb{$-$0.039} \\
OpenREAD & \cg{$-$6.9} & \cg{$+$0.004} & \cg{$-$1.3} & \cb{$-$0.009} \\
dVLM-AD & \cg{$-$5.4} & \cg{$+$0.003} & \cb{$+$2.6} & \cg{$+$0.001} \\
\midrule
Mean (8 VLAs) & \cg{$-$4.2} & \cg{$+$0.019} & \cb{$+$1.4} & \cb{$-$0.012} \\
\bottomrule
\end{tabular*}
\end{table}

\begin{table}[t]
\centering\footnotesize
\caption{\textbf{Effect of CoT for each kind of \hugsim scenario.} Change in HD-Score from never to always using CoT, averaged over the eight VLAs. Green: CoT improves driving performance. Red: CoT degrades it.}
\label{tab:s_hugsim_kinds}
\begin{tabular*}{\columnwidth}{@{\extracolsep{\fill}}llrr@{}}
\toprule
 & Scenario kind & Scenarios & HD-Score $\uparrow$ \\
\midrule
Must act & Route turn & 54 & \cg{$+$0.017} \\
 & Car stopped ahead & 76 & \cg{$+$0.020} \\
\midrule
Keep going & Lane following & 248 & \cb{$-$0.007} \\
 & Slow car ahead & 58 & \cb{$-$0.032} \\
\bottomrule
\end{tabular*}
\end{table}

\begin{table}[t]
\centering\footnotesize
\caption{\textbf{Effect of CoT by \hugsim difficulty level.} Change in HD-Score from never to always using CoT, averaged over the eight VLAs. Green: CoT improves driving performance. Red: CoT degrades it. At every level, CoT improves the HD-Score more when the car must act than when it should keep going.}
\label{tab:s_hugsim_difficulty_action}
\begin{tabular*}{\columnwidth}{@{\extracolsep{\fill}}lrr@{}}
\toprule
Difficulty & Must act $\uparrow$ & Keep going $\uparrow$ \\
\midrule
Easy & \cg{$+$0.009} & \cb{$-$0.009} \\
Medium & \cg{$+$0.019} & \cb{$-$0.035} \\
Hard & \cg{$+$0.040} & \cb{$-$0.006} \\
Extreme & \cg{$+$0.008} & \cg{$+$0.004} \\
\bottomrule
\end{tabular*}
\end{table}

\begin{table}[t]
\centering\footnotesize\setlength{\tabcolsep}{2.5pt}
\caption{\textbf{Effect of CoT on the same road.} \hugsim pairs of scenarios built from the same recording and difficulty level, with the car ahead stopped in one and slow in the other. Behind the stopped car, the car must act to keep making progress; behind the slow car, it can keep going. Change from never to always using CoT: collision rate (\%) and HD-Score. Green: CoT improves driving performance. Red: CoT degrades it. On average, CoT lowers the collision rate behind a stopped car and raises it behind a slow car.}
\label{tab:s_hugsim_same_road}
\begin{tabular*}{\columnwidth}{@{\extracolsep{\fill}}lrrrr@{}}
\toprule
 & \multicolumn{2}{c}{Car stopped (must act)} & \multicolumn{2}{c}{Car slow (keep going)} \\
\cmidrule(lr){2-3}\cmidrule(l){4-5}
VLA & Collisions $\downarrow$ & HD-Score $\uparrow$ & Collisions $\downarrow$ & HD-Score $\uparrow$ \\
\midrule
Alpamayo 1.5 & \cg{$-$2.3} & \cg{$+$0.015} & \cg{$-$4.5} & \cg{$+$0.013} \\
Alpamayo-SFT & \cb{$+$6.8} & \cg{$+$0.026} & \cb{$+$9.1} & \cg{$+$0.016} \\
\textcolor{cfpurple}{Alpamayo-CF} & \cg{$-$9.1} & \cg{$+$0.034} & \cb{$+$20.5} & \cb{$-$0.155} \\
Qwen-Drive & \cg{$-$6.8} & \cg{$+$0.067} & \cb{$+$2.3} & \cb{$-$0.046} \\
Qwen-Drive-RL & \cg{$-$6.8} & \cg{$+$0.015} & 0.0 & \cb{$-$0.001} \\
OneVL & \cg{$-$11.4} & \cg{$+$0.039} & \cb{$+$13.6} & \cb{$-$0.137} \\
OpenREAD & \cg{$-$4.5} & \cb{$-$0.029} & \cb{$+$6.8} & \cb{$-$0.041} \\
dVLM-AD & 0.0 & 0.000 & \cb{$+$2.3} & 0.000 \\
\midrule
Mean & \cg{$-$4.3} & \cg{$+$0.021} & \cb{$+$6.3} & \cb{$-$0.044} \\
\bottomrule
\end{tabular*}
\end{table}

\FloatBarrier
\section{A driver-matching CoT can still degrade the trajectory}\label{sec:s_queue_motion}
\begin{figure}[!htb]
\centering
\includegraphics[width=0.78\columnwidth]{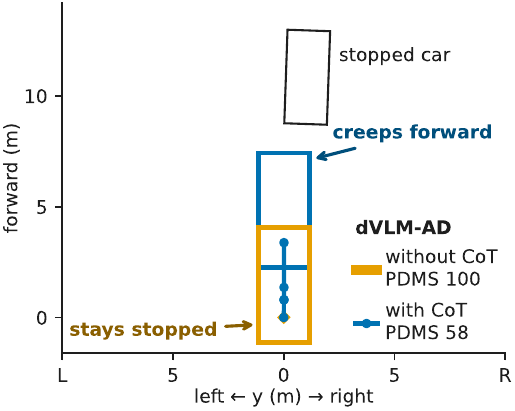}
\caption{\textbf{A driver-matching CoT that degrades the trajectory.} On \navsim, the CoT of dVLM-AD states to stop or slow down behind a stopped car. Without CoT, dVLM-AD stays stopped (PDMS 100). With CoT, it creeps 3.4\,m forward (PDMS 58). %
}
\label{fig:s_queue_motion}
\end{figure}

Across the three open-loop benchmarks, CoT degrades driving over twice as often when it is non-matching as when it is driver-matching (27\% vs.\ 12\%).
Because most generated CoTs match the driver, however, half of all scenes that CoT degrades still have a driver-matching CoT (\mref{fig:correct}, \cref{fig:s_correct_all}a).
This finding does not depend on the score-change margin: halving or doubling the margins of \cref{sec:s_models} still leaves roughly half of degraded scenes with a driver-matching CoT (\cref{tab:s_margin_matching}).
\Cref{fig:s_queue_motion} shows a concrete example on \navsim.
Behind a stopped car, the CoT of dVLM-AD correctly states to stop or slow down, matching the human driver.
Without CoT, dVLM-AD stays stopped, whereas with CoT its trajectory creeps forward toward the stopped car, cutting its PDMS nearly in half.
Because the CoT text alone cannot reveal whether the trajectory carries out the stated action safely, a router must inspect the generated trajectories themselves (\mref{sec:routing}).

\begin{table}[!htb]
\centering\footnotesize
\caption{\textbf{Driver-matching CoTs at three effect margins.} Share of open-loop scenes whose CoT states the human driver's action, among improved scenes and degraded scenes for the six released VLAs of \mref{fig:correct} together. Margin: multiple of the margins in \cref{sec:s_models}.}
\label{tab:s_margin_matching}
\begin{tabular*}{\columnwidth}{@{\extracolsep{\fill}}lrr@{}}
\toprule
Margin & Improved scenes (\%) & Degraded scenes (\%) \\
\midrule
$0.5\times$ & 66 & 54 \\
$1\times$ & 66 & 51 \\
$2\times$ & 64 & 48 \\
\bottomrule
\end{tabular*}
\end{table}

\FloatBarrier
\input{supp/supp_more_cf}
\FloatBarrier
\input{supp/supp_more_clutch}

%% file: supp/tab_s_router_levels.tex
\begin{tabular}{@{}lrrrrrrrrr@{}}
\toprule
 & \multicolumn{3}{c}{\navsim (PDMS $\uparrow$)} & \multicolumn{3}{c}{\nuscenes (L2, m $\downarrow$)} & \multicolumn{3}{c}{\pai (ADE, m $\downarrow$)} \\
\cmidrule(lr){2-4}\cmidrule(lr){5-7}\cmidrule(lr){8-10}
VLA & CoT gain & Clutch gain & Share & CoT gain & Clutch gain & Share & CoT gain & Clutch gain & Share \\
\midrule
Alpamayo 1.5 & \cg{$+$1.63} & \cg{\textbf{$+$6.81}} & 70\% & \cg{$+$0.063} & \cg{\textbf{$+$0.462}} & 85\% & \cb{$-$0.010} & \cg{\textbf{$+$0.121}} & 37\% \\
Alpamayo-SFT & \cb{$-$0.17} & \cg{\textbf{$+$2.72}} & 60\% & \cb{$-$0.006} & \cg{\textbf{$+$0.050}} & 36\% & \cb{$-$0.051} & \cg{\textbf{$+$0.117}} & 34\% \\
\textcolor{cfpurple}{Alpamayo-CF} & \cb{$-$0.45} & \cg{\textbf{$+$1.11}} & 46\% & \cb{$-$0.010} & \cg{\textbf{$+$0.041}} & 37\% & \cb{$-$0.202} & \cg{\textbf{$+$0.045}} & 45\% \\
Qwen-Drive & \cg{$+$0.15} & \cg{\textbf{$+$0.00}} & $<$1\% & \cg{$+$0.010} & \cg{\textbf{$+$0.011}} & 45\% & \cg{$+$0.009} & \cg{\textbf{$+$0.013}} & 15\% \\
Qwen-Drive-RL & \cg{$+$0.27} & \cg{\textbf{$+$0.00}} & $<$1\% & \cg{$+$0.012} & \cg{\textbf{$+$0.011}} & 44\% & \cg{$+$0.015} & \cg{\textbf{$+$0.013}} & 16\% \\
OneVL & \cg{$+$2.80} & \cg{\textbf{$+$0.41}} & 21\% & \cb{$-$0.102} & \cg{\textbf{$+$0.021}} & 36\% & \cb{$-$0.254} & \cg{\textbf{$+$0.234}} & 48\% \\
OpenREAD & \cb{$-$0.40} & \cg{\textbf{$+$0.86}} & 36\% & \cg{$+$0.006} & \cg{\textbf{$+$0.001}} & 5\% & \cb{$-$0.001} & \cg{\textbf{$+$0.007}} & 24\% \\
dVLM-AD & \cb{$-$5.76} & \cg{\textbf{$+$1.66}} & 26\% & \cb{$-$0.139} & \cg{\textbf{$+$0.175}} & 81\% & \cb{$-$0.381} & \cg{\textbf{$+$0.389}} & 56\% \\
\bottomrule
\end{tabular}

%% file: supp/tab_s_collisions.tex
\begin{tabular*}{\columnwidth}{@{\extracolsep{\fill}}lrrr@{}}
\toprule
 & \multicolumn{3}{c}{Collision rate (\%) $\downarrow$} \\
\cmidrule(l){2-4}
VLA & Never & Always & Clutch \\
\midrule
Alpamayo 1.5 & 9.46 & 8.46 & \textbf{5.87} \\
Alpamayo-SFT & 1.32 & 1.17 & \textbf{0.99} \\
\textcolor{cfpurple}{Alpamayo-CF} & 1.19 & 1.18 & \textbf{0.96} \\
Qwen-Drive & 1.59 & \textbf{1.55} & \textbf{1.55} \\
Qwen-Drive-RL & 1.44 & \textbf{1.31} & \textbf{1.31} \\
OneVL & 2.11 & 1.40 & \textbf{1.33} \\
OpenREAD & 10.87 & 10.92 & \textbf{10.64} \\
dVLM-AD & 15.00 & 19.66 & \textbf{14.10} \\
\bottomrule
\end{tabular*}

%% file: supp/tab_s_navsim_metrics.tex
\begin{tabular*}{\columnwidth}{@{\extracolsep{\fill}}lrrr@{}}
\toprule
 & \multicolumn{3}{c}{Clutch minus the better fixed policy} \\
VLA & Collision score $\uparrow$ & Drivable area $\uparrow$ & Progress $\uparrow$ \\
\midrule
Alpamayo 1.5 & \cg{$+$2.198} & \cg{$+$5.137} & \cg{$+$6.478} \\
Alpamayo-SFT & \cg{$+$0.177} & \cg{$+$2.034} & \cg{$+$2.814} \\
\textcolor{cfpurple}{Alpamayo-CF} & \cg{$+$0.214} & \cg{$+$0.535} & \cg{$+$1.267} \\
Qwen-Drive & 0.000 & 0.000 & \cg{$+$0.002} \\
Qwen-Drive-RL & 0.000 & 0.000 & \cg{$+$0.001} \\
OneVL & \cg{$+$0.062} & \cg{$+$0.313} & \cg{$+$0.694} \\
OpenREAD & \cg{$+$0.194} & \cg{$+$0.791} & \cg{$+$0.833} \\
dVLM-AD & \cg{$+$0.729} & \cg{$+$1.128} & \cg{$+$1.835} \\
\midrule
Matches or beats both & 8/8 & 8/8 & 8/8 \\
\bottomrule
\end{tabular*}

%% file: supp/tab_s_openloop_metrics.tex
\begin{tabular*}{\textwidth}{@{\extracolsep{\fill}}lrrrrrrrr@{}}
\toprule
 & \multicolumn{4}{c}{Endpoint error at 3\,s (m) $\downarrow$} & \multicolumn{4}{c}{Speed MAE through 3\,s (m/s) $\downarrow$} \\
\cmidrule(lr){2-5}\cmidrule(lr){6-9}
 & \multicolumn{2}{c}{\nuscenes} & \multicolumn{2}{c}{\pai} & \multicolumn{2}{c}{\nuscenes} & \multicolumn{2}{c}{\pai} \\
\cmidrule(lr){2-3}\cmidrule(lr){4-5}\cmidrule(lr){6-7}\cmidrule(lr){8-9}
VLA & Fixed & Clutch & Fixed & Clutch & Fixed & Clutch & Fixed & Clutch \\
\midrule
Alpamayo 1.5 & 3.953 & \textbf{2.920} & 1.166 & \textbf{1.030} & 1.284 & \textbf{0.942} & 0.379 & \textbf{0.340} \\
Alpamayo-SFT & 1.411 & \textbf{1.314} & 1.302 & \textbf{1.177} & 0.471 & \textbf{0.436} & 0.423 & \textbf{0.381} \\
\textcolor{cfpurple}{Alpamayo-CF} & 1.366 & \textbf{1.300} & 1.191 & \textbf{1.181} & 0.447 & \textbf{0.422} & 0.383 & \textbf{0.381} \\
Qwen-Drive & 1.837 & \textbf{1.809} & 1.385 & \textbf{1.370} & 0.624 & \textbf{0.615} & 0.473 & \textbf{0.470} \\
Qwen-Drive-RL & 1.863 & \textbf{1.833} & 1.415 & \textbf{1.399} & 0.696 & \textbf{0.687} & 0.681 & \textbf{0.678} \\
OneVL & 1.811 & \textbf{1.765} & 3.270 & \textbf{3.090} & 0.607 & \textbf{0.591} & 1.019 & \textbf{0.971} \\
OpenREAD & 1.547 & \textbf{1.541} & 2.956 & \textbf{2.943} & 0.488 & \textbf{0.486} & 0.845 & \textbf{0.840} \\
dVLM-AD & 3.894 & \textbf{3.538} & 4.346 & \textbf{3.820} & 1.030 & \textbf{0.922} & 1.381 & \textbf{1.208} \\
\bottomrule
\end{tabular*}

%% file: supp/supp_more_cf.tex
\section{Counterfactual supervision: further results}\label{sec:s_more_cf}
We run two controls to verify that \Stwo's higher CoT-following rate (\mref{tab:cf_payoff}) comes from counterfactual supervision rather than from reinforcement learning or chance behavior without CoT.

\paragraph{Reinforcement learning without counterfactual supervision.}\label{sec:s_rl_control}
Because \Stwo applies GRPO after counterfactual finetuning (\cref{tab:s_stage2_recipe}), we test whether reinforcement learning (RL) alone makes the trajectory follow a counterfactual CoT more often.
We continue training Alpamayo-SFT on the \navsim, \nuscenes, and \pai training splits with the same RL rewards, frozen VLM, and number of RL steps used for \Stwo.
Alpamayo-SFT + RL follows a counterfactual CoT about as often as Alpamayo-SFT (\cref{tab:s_rl_following}), whereas \Stwo follows it $1.8\times$ as often.
RL alone therefore does not explain the gain in CoT following.

\begin{table}[!htb]
\centering\footnotesize
\caption{\textbf{How often the trajectory follows a counterfactual CoT, with and without reinforcement learning (RL).} Follows CF CoT: share of \pai trajectories that follow a counterfactual CoT, as in \mref{tab:cf_payoff}. Alpamayo-SFT + RL: Alpamayo-SFT after RL with the same rewards and number of steps as \Stwo.}
\label{tab:s_rl_following}
\input{supp/tab_s_rl_following}
\end{table}

\paragraph{Trajectories without CoT.}
A trajectory can occasionally carry out the action of a counterfactual CoT by chance, without reading the CoT.
We measure this chance rate on trajectories generated without CoT in the same \pai scenes (\cref{tab:s_following_judges}).
Every released VLA follows a counterfactual CoT under $1.4\times$ as often as its trajectory without CoT carries out that action, whereas \Stwo follows it over $3\times$ as often.

\begin{table}[!htb]
\centering\footnotesize\setlength{\tabcolsep}{2pt}
\caption{\textbf{How often the trajectory follows a counterfactual CoT compared with trajectories without CoT.} CF CoT: share (\%) of \pai trajectories that follow a counterfactual CoT, as in \mref{tab:cf_payoff}. Without CoT: share (\%) of trajectories generated without CoT in the same scenes that carry out the action of the counterfactual CoT. Evaluated across six VLAs on the \pai test scenes.}
\label{tab:s_following_judges}
\begin{tabular*}{\columnwidth}{@{\extracolsep{\fill}}lrr@{}}
\toprule
VLA & CF CoT (\%) & Without CoT (\%) \\
\midrule
Alpamayo 1.5 & 15.1 & 11.3 \\
Alpamayo-SFT & 24.8 & 12.3 \\
\textcolor{cfpurple}{Alpamayo-CF} & 44.5 & 12.9 \\
\midrule
Qwen-Drive & 17.9 & 14.0 \\
Qwen-Drive-RL & 13.8 & 11.1 \\
OpenREAD & 25.2 & 20.9 \\
\bottomrule
\end{tabular*}
\end{table}

%% file: supp/tab_s_rl_following.tex
\begin{tabular*}{\columnwidth}{@{\extracolsep{\fill}}lr@{}}
\toprule
VLA & Follows CF CoT (\%) $\uparrow$ \\
\midrule
Alpamayo-SFT & 24.8 \\
Alpamayo-SFT + RL & 25.3 \\
\textcolor{cfpurple}{Alpamayo-CF} & 44.5 \\
\bottomrule
\end{tabular*}

%% file: supp/supp_more_clutch.tex
\section{Extended Clutch analysis}\label{sec:s_more_clutch}
We report two additional checks showing that Clutch's routing gains extend across all eight VLAs in both closed and open loop.

\paragraph{Closed-loop routing gains in \hugsim.}
In the main paper, \mref{fig:teaser}b summarizes Clutch's closed-loop oracle share as a mean over all eight VLAs, and \cref{tab:s_router_levels} lists the per-VLA breakdown in open loop.
\Cref{tab:s_hugsim_oracle} lists the matching per-VLA breakdown in closed-loop \hugsim, where the oracle selects the higher-scoring drive between never and always using CoT in each scenario.
Clutch captures part of the oracle gain for every VLA, and over half of it for \Stwo, achieving both the largest closed-loop routing gain and the highest oracle share of all eight VLAs.

\begin{table}[!htb]
\centering\footnotesize\setlength{\tabcolsep}{3pt}
\caption{\textbf{Closed-loop routing gains in \hugsim.} Oracle: HD-Score of selecting the higher-scoring fixed-policy drive in each scenario. Clutch gain and oracle gain: HD-Score gain over the better fixed policy. Share: oracle share of Clutch. Green: the score improves. Never, Always, and Clutch scores are in \mref{tab:hugsim}.}
\label{tab:s_hugsim_oracle}
\begin{tabular*}{\columnwidth}{@{\extracolsep{\fill}}lrrrr@{}}
\toprule
VLA & Oracle $\uparrow$ & Clutch gain $\uparrow$ & Oracle gain $\uparrow$ & Share $\uparrow$ \\
\midrule
Alpamayo 1.5 & 0.304 & \cg{\textbf{$+$0.021}} & $+$0.065 & 32\% \\
Alpamayo-SFT & 0.397 & \cg{\textbf{$+$0.005}} & $+$0.034 & 16\% \\
\textcolor{cfpurple}{Alpamayo-CF} & 0.393 & \cg{\textbf{$+$0.028}} & $+$0.052 & 53\% \\
Qwen-Drive & 0.347 & \cg{\textbf{$+$0.005}} & $+$0.028 & 16\% \\
Qwen-Drive-RL & 0.299 & \cg{\textbf{$+$0.012}} & $+$0.027 & 44\% \\
OneVL & 0.353 & \cg{\textbf{$+$0.012}} & $+$0.045 & 26\% \\
OpenREAD & 0.322 & \cg{\textbf{$+$0.004}} & $+$0.021 & 19\% \\
dVLM-AD & 0.076 & \cg{\textbf{$+$0.001}} & $+$0.007 & 20\% \\
\bottomrule
\end{tabular*}
\end{table}

\paragraph{When Clutch selects CoT.}
For the three Alpamayo VLAs, \mref{fig:counterfactual}b shows that Clutch selects CoT far more often when CoT improves driving than when it degrades it.
\Cref{tab:s_selection} extends this check to all eight VLAs.
For every VLA, Clutch selects CoT substantially more often (up to $3\times$ as often) in improved scenes than in degraded scenes, showing that it discriminates helpful from harmful CoTs rather than collapsing to a fixed bias.

\begin{table}[!htb]
\centering\footnotesize
\caption{\textbf{How often Clutch selects CoT.} Share of open-loop scenes in which Clutch selects the trajectory with CoT, in scenes that CoT improves and scenes that CoT degrades (extending \mref{fig:counterfactual}b to all eight VLAs). For the Qwen VLAs, we average Clutch's choices over the six trajectories of each scene.}
\label{tab:s_selection}
\begin{tabular*}{\columnwidth}{@{\extracolsep{\fill}}lrr@{}}
\toprule
VLA & Improved scenes (\%) & Degraded scenes (\%) \\
\midrule
Alpamayo 1.5 & 77 & 25 \\
Alpamayo-SFT & 70 & 33 \\
\textcolor{cfpurple}{Alpamayo-CF} & 70 & 27 \\
Qwen-Drive & 86 & 56 \\
Qwen-Drive-RL & 83 & 48 \\
OneVL & 74 & 24 \\
OpenREAD & 64 & 41 \\
dVLM-AD & 65 & 22 \\
\bottomrule
\end{tabular*}
\end{table}